\documentclass[letterpaper]{article}
\usepackage[preprint]{aaai2027}
\usepackage[hyphens]{url}
\usepackage{graphicx}
\usepackage{natbib}
\usepackage{caption}
\usepackage{amsmath,amssymb}
\usepackage{booktabs}
\usepackage{array}
\usepackage{tabularx}
\usepackage{longtable}
\usepackage{float}
\usepackage{needspace}
\usepackage{algorithm}
\usepackage{algpseudocode}

\graphicspath{{rope_figures/}}
\newcommand{\ropequalitycostfigure}{rope_quality_cost_singlecol_v2.pdf}

\renewcommand{\arraystretch}{1.0}

\title{\textsc{ROPE}: Relational Orchestration of Parallel Evidence for Multi-Hop RAG}
\author{
    Hangqi Ren\textsuperscript{1}\equalcontrib,
    Zhaobo Zhang\textsuperscript{1}\equalcontrib,
    Guowei Li\textsuperscript{1},
    Yulong Han\textsuperscript{1},\\
    Yunlong Hou\textsuperscript{1},
    Hao Ya\textsuperscript{2},
    Donggang Cao\textsuperscript{1}\corresponding
}
\affiliations{
    \textsuperscript{1}School of Computer Science, Peking University, Beijing, China\\
    \textsuperscript{2}LiaoNing Finance and Trade College\\
    2501213336@stu.pku.edu.cn, zhang\_zb@pku.edu.cn, 2601112032@stu.pku.edu.cn,\\
    yulonghan@stu.pku.edu.cn, hyl18736691161@stu.pku.edu.cn,
    lc-hya@lncmxy.edu.cn, caodg@pku.edu.cn
}

\begin{document}
\maketitle

\begin{abstract}
Knowledge-graph-augmented RAG (KG-RAG) connects information across documents through entity--relation graphs, providing a natural mechanism for recovering evidence chains in multi-hop QA. However, existing KG-RAG methods tend to use relations at individual stages rather than throughout the retrieval process. During ranking, relation signals are often reduced to node or document scores and no longer guide evidence assembly across hops. Without such guidance, evidence can be highly relevant or graph-connected but still fail to follow the question's relation structure, producing an incomplete or incorrect chain. To address this, we present \emph{Relation-Driven Throughout}, a design principle that makes relations the organizing structure of multi-hop retrieval, and implement it as ROPE. ROPE preserves and anchors corpus relations in a sentence-level implicit graph. It compiles the question into dependency-aware relation queries, retrieves candidate sentences for them in parallel, and uses controlled assembly to form compact evidence groups. Across HotpotQA, 2WikiMultihopQA, and MuSiQue, ROPE achieves 4.7\% higher average accuracy than the strongest baseline under a common encoder and answer model. It also improves evidence density and complete-chain coverage under a fixed budget while maintaining low online latency and token consumption. Ablations confirm the contribution of relation-driven design at each evaluated stage.

\end{abstract}

\begin{links}
    \link{Code}{https://github.com/syswonder/ROPE}
\end{links}

\section{Introduction}
\label{sec:introduction}

Retrieval-Augmented Generation (RAG) gives large language models access to external knowledge, improving accuracy, verifiability, and access to current information on knowledge-intensive tasks~\citep{lewis2020rag}. Standard RAG ranks text fragments independently by their semantic similarity to the question. The retrieved fragments are therefore not guaranteed to form a coherent evidence chain. This limitation is especially pronounced in multi-hop QA, where the retriever must recover a complete cross-document chain that follows the question's relation structure and maintains consistent intermediate entities~\citep{yang2018hotpotqa,ho2020twiki,trivedi2022musique}. A missing bridge or an inconsistent entity can leave the final context unable to support the answer. Simply adding more context does not solve this problem and may introduce irrelevant text that interferes with generation~\citep{liu2024lost,yoran2024robust}.

One line of work obtains evidence sequentially through question decomposition or iterative search. MDR extends candidate paths with beam search~\citep{xiong2021mdr}, Baleen condenses evidence between rounds~\citep{khattab2021baleen}, and IRCoT alternates retrieval with intermediate reasoning~\citep{trivedi2023ircot}. Evidence from one hop can guide the next, but this creates a serial dependency on intermediate answers. Early errors can then affect later retrieval steps, and each hop requires additional model calls.

The second line, KG-RAG, organizes a corpus through links among entities, relations, passages, or sentences. These links turn multi-hop retrieval from independent text matching into a structured search problem. HippoRAG, HippoRAG2, LinearRAG, and G-Reasoner use associative memory, graph propagation, implicit text graphs, or learned graph inference~\citep{gutierrez2024hipporag,gutierrez2025hipporag2,zhuang2026linearrag,luo2026greasoner}. GNN-RAG and G-Retriever organize retrieval results as reasoning paths or connected subgraphs~\citep{mavromatis2025gnnrag,he2024gretriever}. Across these approaches, graph structure provides a natural basis for recovering cross-document evidence chains.

Current KG-RAG methods, however, use relations mainly within individual stages. Relations define the offline graph and may guide seed activation or message passing. During ranking, they are usually reduced to separate scores for nodes, sentences, or documents. Consequently, the final candidates may not follow the question's relation dependencies or connect through the same intermediate entity.

Without these constraints, independently ranked candidates may match different question relations but refer to different intermediate entities. Combining them can produce a broken or incorrect chain. Even a connected path or subgraph may still violate the question's dependencies. Multi-hop retrieval must therefore do more than find evidence for each relation. It must bind that evidence through consistent entities according to the question's relation structure.

These observations motivate \emph{Relation-Driven Throughout}. In this view, relations organize the full multi-hop retrieval process rather than serving only as features for graph construction or scoring. They determine what the corpus representation preserves, how the question is compiled into retrieval targets, and how candidates are retrieved and connected. Retrieval then centers on evidence that satisfies the question's relation structure, rather than on independently relevant texts.

We implement this principle in \textbf{ROPE} (\emph{Relational Orchestration of Parallel Evidence}). ROPE stores raw sentences in a sentence-level implicit graph, avoiding the relation loss caused by explicit triple extraction. Summary anchors and contextual alias links expose the entities involved in these relations. ROPE then compiles the question into dependency-aware atomic relation queries and retrieves an independent candidate layer for each query in parallel. Finally, it binds candidates across layers according to relation dependencies. Selectivity constraints prevent excessive expansion and produce compact evidence groups with minimal noise. With this design, relations are no longer confined to individual stages. They guide evidence representation, discovery, and connection throughout multi-hop retrieval.

We evaluate ROPE on HotpotQA, 2WikiMultihopQA, and MuSiQue with Qwen3-Embedding-0.6B for retrieval and GPT-4o-mini for answering. ROPE ranks first on every end-to-end metric we report. Under a fixed budget, sentence-level retrieval improves evidence density and controlled assembly improves complete-chain coverage. The gains are largest on MuSiQue, where evidence chains are longer and more dispersed. Meanwhile, parallel relation retrieval and single-pass evidence assembly reduce online latency, while sentence-level delivery reduces irrelevant context and token use.

Our main contributions are as follows:
\begin{itemize}
    \item We introduce \emph{Relation-Driven Throughout}, a relation-centered view of retrieval. It elevates relations from local signals to an organizing principle for the entire multi-hop retrieval process: relation preservation, question compilation, candidate retrieval, and evidence assembly.

    \item We develop ROPE, which combines a sentence-level implicit relation index, entity-identity augmentation, one-shot relation decomposition, parallel retrieval, and controlled assembly. Together, these components turn scattered relation instances into complete, entity-consistent evidence groups.

    \item Experiments on three benchmarks show that ROPE improves answer quality, evidence density, and complete-chain coverage while maintaining low latency and token consumption. Ablations isolate the contribution of relation-driven design to corpus representation, question organization, and evidence assembly.
\end{itemize}

\section{Related Work}
\label{sec:related-work}

\paragraph{Structured Corpus and Relation Representation.}
KG-RAG methods organize corpora through entities and relations. HippoRAG builds a knowledge graph for associative retrieval~\citep{gutierrez2024hipporag}. E$^2$GraphRAG eliminates explicit relation extraction and streamlines graph indexing~\citep{zhao2025e2graphrag}, while KG$^2$RAG expands retrieved chunks along knowledge-graph links~\citep{zhu2025kg2rag}. RAPTOR and GraphRAG use summary hierarchies and entity communities~\citep{sarthi2024raptor,edge2024graphrag}. Prior work also compares passage-, sentence-, and proposition-level retrieval under fixed context budgets~\citep{chen2024densex}. LinearRAG preserves implicit links from raw sentences in an entity--sentence--passage graph but returns passages to the generator~\citep{zhuang2026linearrag}. ROPE adopts a sentence-level implicit representation, recovers identities for cross-sentence connections, and uses sentences for retrieval and delivery.

\paragraph{Multi-Hop Decomposition and Retrieval Execution.}
Dense retrieval encodes the full question as one vector~\citep{karpukhin2020dpr}. Multi-hop methods instead update retrieval as reasoning proceeds. GoldEn Retriever generates new queries from earlier evidence~\citep{qi2019golden}; MDR expands document paths with beam search; and Baleen condenses evidence between retrieval rounds~\citep{xiong2021mdr,khattab2021baleen}. Least-to-Most decomposes complex questions into a sequence of simpler subproblems~\citep{zhou2023leasttomost}, while IRCoT and ITER-RETGEN alternate retrieval with reasoning or generation~\citep{trivedi2023ircot,shao2023iterretgen}. Multi-round methods can refine later retrieval, but they execute serially. ROPE extracts the atomic relations and their dependencies once, then retrieves them in parallel.

\paragraph{Graph Propagation and Evidence Selection.}
KG-RAG supports several forms of graph retrieval. HippoRAG2 runs Personalized PageRank over graph topology~\citep{gutierrez2025hipporag2}. GFM-RAG and G-Reasoner train graph models to retrieve relevant nodes or documents~\citep{luo2025gfmrag,luo2026greasoner}. GNN-RAG identifies candidate entities from question--relation matches and then extracts reasoning paths~\citep{mavromatis2025gnnrag}. G-Retriever selects compact subgraphs using the textual relevance of nodes and edges~\citep{he2024gretriever}. Other methods optimize text after retrieval: RankRAG and RECOMP rerank or select context, while LLMLingua and LongLLMLingua compress it~\citep{yu2024rankrag,xu2024recomp,jiang2023llmlingua,jiang2024longllmlingua}. Across these methods, relation use generally ends with relevance scores, paths, or subgraphs. ROPE instead uses relation constraints to assemble cross-document evidence.

\begin{figure*}[t]
\centering
\includegraphics[width=\textwidth]{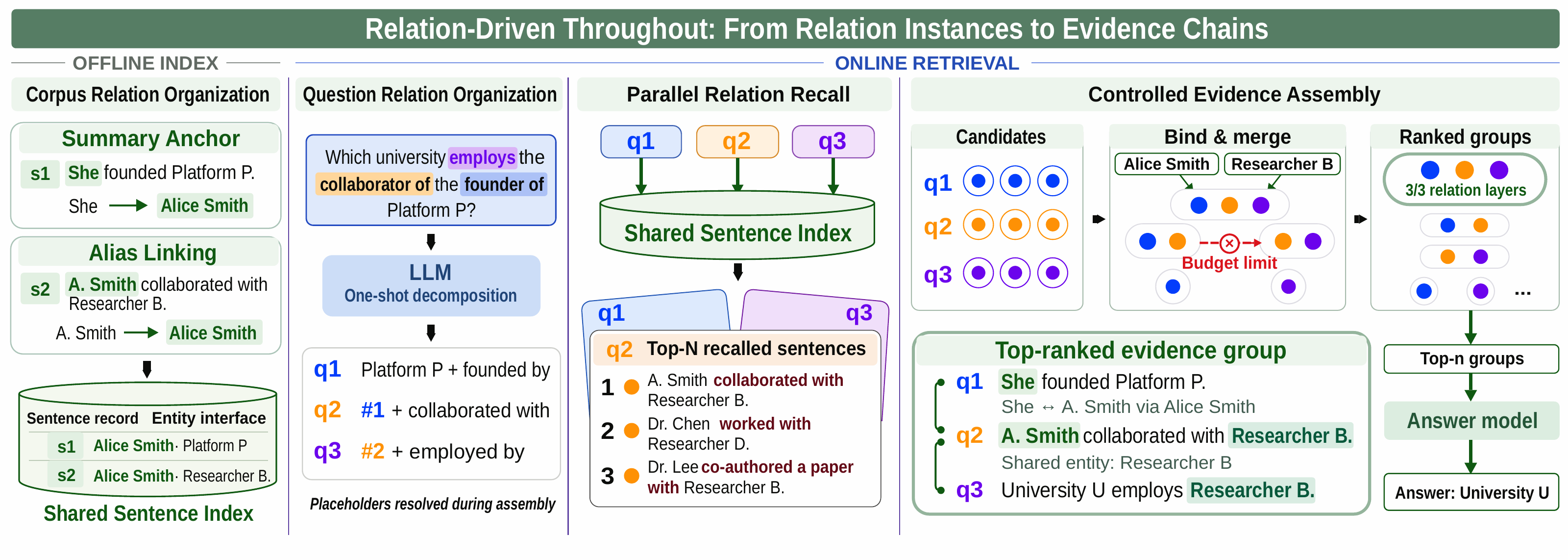}
\caption{Overall pipeline of ROPE.}
\label{fig:rope-system-overview}
\end{figure*}

\section{Method}
\label{sec:method}

ROPE embodies \emph{Relation-Driven Throughout}, with relations guiding every stage of retrieval.

\subsection{Overview}
\label{sec:method-overview}

Figure~\ref{fig:rope-system-overview} illustrates ROPE's four-stage pipeline for a corpus $\mathcal D$ and a multi-hop question $q$. First, corpus-side organization stores relations in a sentence-level implicit graph and creates entity interfaces with summary anchors and contextual aliases. Second, question-side organization extracts the atomic relation queries and their dependencies. It also treats the question as a relation that virtually connects its entities. Third, parallel retrieval builds one candidate layer for each relation. Finally, controlled assembly connects candidates across layers through shared entities, subject to dependency and selectivity constraints. The result is a set of compact evidence groups that align with the question's relation structure.

\subsection{Offline Corpus-Side Relation Organization}
\label{sec:text-entity-extraction-full}

Explicit knowledge graphs often use OpenIE to convert sentences into entity--relation--entity triples~\citep{angeli2015openie}. Relations that are missed, normalized incorrectly, or expressed by multiple predicates may never enter the graph. Extraction quality therefore limits recall~\citep{bhardwaj2019carb,gashteovski2022benchie,zhuang2026linearrag}. ROPE keeps the raw sentences and avoids this loss. The relations remain implicit, however, and their arguments may be obscured by pronouns, omitted subjects, or name variants. ROPE addresses both problems with a sentence-level implicit graph, summary anchors, and contextual aliases.

\paragraph{\textit{Sentence as Relation Carrier: Sentence-Level Implicit Relation Graph.}}

ROPE treats each sentence as one relation instance. It assigns no structured predicate label and instead preserves the full natural-language context.

Let $t_p$ and $d_p$ be the title and body of passage $p$. ROPE splits $d_p$ into sentences $s_{p,j}$ with spaCy~\citep{honnibal2020spacy} and extracts $\mathcal E_{p,j}$ from each sentence and $\mathcal E^{\mathrm{title}}_p$ from the title. The sentence-level implicit relation index is
\begingroup\small
\begin{equation}
\label{eq:implicit-relation-index}
\mathcal R
=
\left\{
r_{p,j}=\left(s_{p,j},t_p,
\mathcal E_{p,j},\mathcal E^{\mathrm{title}}_p\right)
\right\}_{p,j}.
\end{equation}
\endgroup

ROPE removes ordinal and cardinal mentions, normalizes the remaining entity names, and stores those names in the index. Each sentence retains its relation expression, while its entity interface provides binding positions for cross-sentence links. Relation types are matched at query time through semantic similarity rather than stored as explicit edge labels.

Explicit mentions alone are not enough. A person may later appear as ``he'' or ``she,'' and an entity may have a full name, abbreviation, or alias. ROPE augments sentence interfaces with stable identities under \emph{Coreference as Relation}.

\paragraph{\mbox{\textit{Coreference as Relation: Referential Recovery.}}}

\begin{figure}[t]
\centering
\includegraphics[width=0.95\columnwidth]{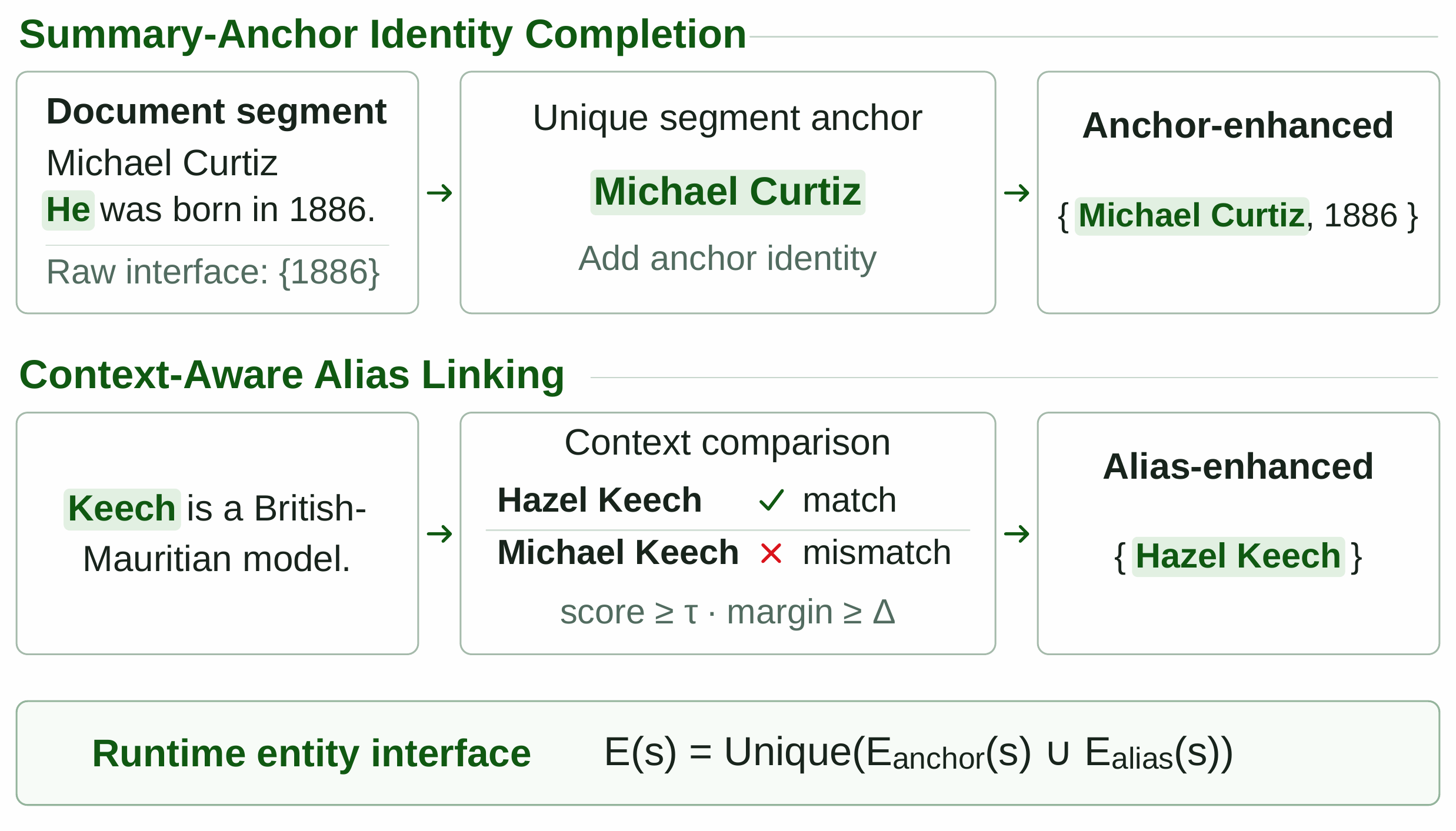}
\caption{Corpus-side relation anchoring. Summary anchors and context-aware alias linking jointly form the runtime entity interface for cross-sentence connections.}
\label{fig:corpus-relation-anchoring}
\end{figure}

A relation can connect evidence across sentences only when its arguments have stable identities. Figure~\ref{fig:corpus-relation-anchoring} shows the two recovery steps: summary anchors add passage identity when a sentence lacks an explicit subject, and contextual alias linking unifies different names for one entity.

\paragraph{\textit{Anchor as Relation: Summary-Anchor Identity Completion.}}

A passage title often names its central entity. Later sentences may refer to that entity with a pronoun or abbreviation, or omit it altogether. ROPE uses the title as a summary anchor and adds its identity to each sentence interface.

For a passage $p$ with a valid title $t_p$, the anchor-augmented interface of sentence $s_{p,j}$ is
\begingroup\small
\begin{equation}
\label{eq:anchor-augmented-interface}
\mathcal E^{\mathrm{anchor}}_{p,j}
=
\mathrm{Unique}\!\left(
\mathcal E_{p,j}
\cup \mathcal E^{\mathrm{title}}_p
\cup \{\nu(t_p)\}
\right).
\end{equation}
\endgroup

Here, $\nu(\cdot)$ denotes name normalization. The interface retains both the title NER entities $\mathcal E^{\mathrm{title}}_p$ and the normalized full title $\nu(t_p)$. A numeric title with no semantic content contributes no anchor and leaves $\mathcal E_{p,j}$ unchanged. For corpora without titles, an LLM can generate short anchors offline.

The operation only augments the entity interface; it neither performs explicit coreference resolution nor rewrites the sentence. For example, if a passage titled ``Alice Smith'' contains ``She later directed the film,'' ROPE adds Alice Smith to the interface while leaving the sentence unchanged.

\paragraph{\textit{Aliases as Relation: Context-Aware Alias Linking.}}

Summary anchors recover entities hidden by pronouns or omission, but they do not unify explicit name variants. A full name, abbreviation, or cross-language form may refer to the same entity and yet fail to match exactly.

ROPE disambiguates aliases with contextual representations~\citep{wu2020scalable}. For each mention $m$, it builds a small set $\mathcal C(m)$ of canonical candidates using core-token overlap, name specificity, and abbreviation compatibility. Let $x_m$ and $x_c$ denote the mention and candidate contexts. Their score and best link are
\begingroup\fontsize{8.5}{9.5}\selectfont
\begin{equation}
\label{eq:contextual-alias-score}
s(m,c)=f_\theta(x_m)^\top f_\theta(x_c),
\quad
c^*(m)=\arg\max_{c\in\mathcal C(m)}s(m,c),
\end{equation}
\endgroup
where $f_\theta$ is a normalized encoder. ROPE accepts the best link only when its score is at least $\tau$ and exceeds the runner-up $\rho(m)$ by at least $\Delta$. The augmented interface is
\begingroup\fontsize{8.5}{9.5}\selectfont
\begin{equation}
\label{eq:alias-augmented-interface}
\begin{aligned}
\mathcal E(s_{p,j})=\mathrm{Unique}\Bigl(
&\mathcal E^{\mathrm{anchor}}_{p,j}\cup
\{c^*(m):m\in\mathcal E_{p,j},\\
&s(m,c^*)\ge\tau,
s(m,c^*)-\rho(m)\ge\Delta\}\Bigr).
\end{aligned}
\end{equation}
\endgroup

The resulting interface combines summary anchors with accepted aliases. Relation instances obscured by references or name variants can then connect across sentences.

\subsection{Question-Side Relation Organization}
\label{sec:question-decomposition-retrieval-full}

Corpus-side organization preserves relation instances and exposes their arguments through entity interfaces. ROPE organizes the question at two levels. The full question serves as a global relation that virtually connects its entities. One LLM call extracts the atomic relations and their dependencies.

\paragraph{\textit{Question as Relation: Question Relations and Virtual Connections.}}

Multi-hop questions often mention several entities. ROPE uses the full question as a relation so that these entities can form virtual links even when they never co-occur in one evidence sentence. The resulting links connect evidence from separate branches.

ROPE extracts question entities with the same extraction, normalization, and alias-linking pipeline used for the corpus:
\begingroup\small
\begin{equation}
\label{eq:question-entity-interface}
\begin{array}{l@{\;}c@{\;}l}
\mathcal M_q
&=&\{\nu(m):m\in\mathrm{NER}(q)\},\\
\widehat{\mathcal E}^{q}
&=&\mathrm{Unique}
\left(
\mathcal M_q\cup\mathrm{Alias}(\mathcal M_q)
\right).
\end{array}
\end{equation}
\endgroup
Here $\mathrm{Alias}(\cdot)$ returns uniquely aligned canonical identities; during assembly, $\widehat{\mathcal E}^{q}$ connects cross-branch groups.

\paragraph{\textit{Relations at Once: One-Shot Relation-Chain Decomposition.}}

Iterative retrieval predicts an intermediate answer before forming the next query. This creates a serial dependency, and an early error can redirect all later retrieval.

ROPE avoids this serial dependency by using one LLM call to decompose the question into atomic relation queries and their dependencies:
\begingroup\small
\begin{equation}
\label{eq:one-shot-relation-decomposition}
Q(q)
=
\{(q_k,\mathrm{Dep}(k),y_k)\}_{k=1}^{K},
\end{equation}
\endgroup
Here $q_k$ is the $k$-th atomic query, $\mathrm{Dep}(k)$ lists its dependencies, and $y_k$ indicates whether it requires new evidence.

An unresolved answer from an earlier query appears as a $\#i$ placeholder in later queries. The LLM can therefore expose all required retrieval relations in one decomposition without knowing the intermediate entities. This separation allows each query to retrieve candidates in parallel based on its relation semantics, while entity dependencies are resolved during assembly.

\subsection{Relation-Driven Retrieval}
\label{sec:relation-driven-retrieval}

\begin{figure}[t]
\centering
\includegraphics[width=0.95\columnwidth]{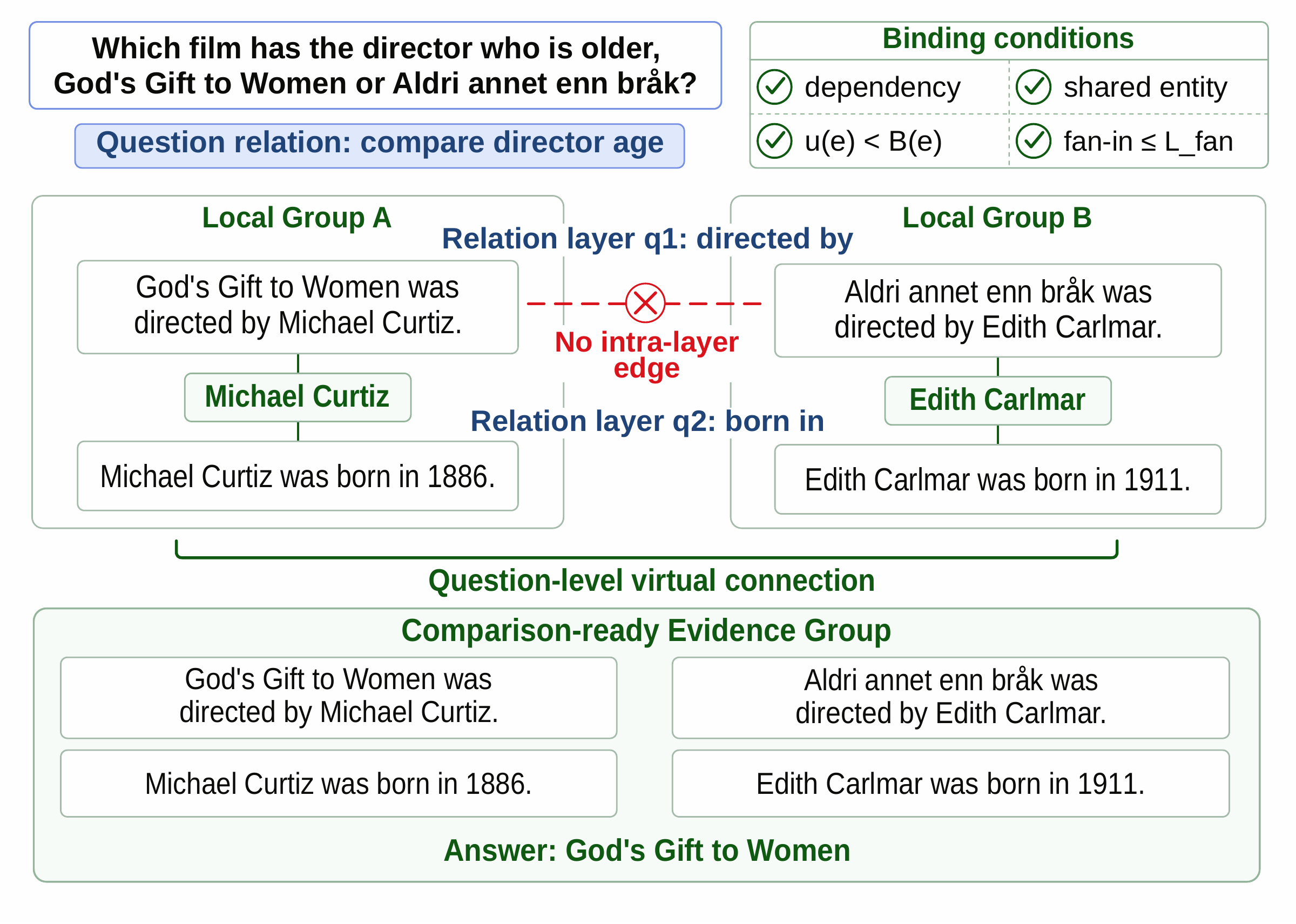}
\caption{Controlled assembly for a comparison question. Argument binding connects candidates across relation layers, and the question-level virtual relation joins the local chains.}
\label{fig:controlled-evidence-assembly}
\end{figure}

After question preprocessing, ROPE first retrieves candidates for each relation, then assembles them under relation-dependency and entity-selectivity constraints. Figure~\ref{fig:controlled-evidence-assembly} shows the process for a comparison question.

\paragraph{\textit{{Relation as Recall: Parallel Relation Recall}}}
\label{sec:parallel-relation-retrieval-full}

Each atomic query represents a single relation in the question. Rather than rank all evidence with one full-question vector, ROPE maintains a separate candidate layer for every relation.

Let $\mathbf h(\cdot)$ be a sentence encoder. The candidate set for relation query $k$ is
\begingroup\small
\begin{equation}
\label{eq:parallel-relation-recall}
\mathcal S_k
=
\mathrm{Top}_{N_k}
\left\{
\mathbf h(q_k)^\top\mathbf h(s):
s\in\mathcal R
\right\},
\end{equation}
\endgroup
where $\mathcal R$ is the implicit relation index. Let $\mathrm{PH}(q_k)$ be the unresolved placeholders in $q_k$, such as $\#i$. The retrieval budget depends on whether the query contains a known entity:
\begingroup\small
\begin{equation}
\label{eq:adaptive-relation-recall-budget}
N_k=
\begin{cases}
0,
&
y_k=\texttt{False},\\
N_{\mathrm{large}},
&
\mathrm{PH}(q_k)\neq\emptyset,\\
N_{\mathrm{small}},
&
\mathrm{PH}(q_k)=\emptyset.
\end{cases}
\end{equation}
\endgroup

Queries with known entities use a small budget for precise retrieval. Placeholder queries lack the intermediate entity and use a larger budget to cover more possible relation instances. Aggregation steps do not retrieve evidence. All relation layers search the same index independently and in parallel, with no shared ranking or intermediate answer.

After retrieval, an entity in a high-ranked sentence may uniquely identify an unretrieved passage. ROPE then adds a single representative sentence from that passage to the corresponding relation layer. This step fills local recall gaps without starting another serial search. The output remains separated by relation, and the next stage determines which candidates form a valid chain.

\paragraph{\textit{{Relation as Constraint: Controlled Evidence Assembly}}}
\label{sec:group-construction-full}

The candidate sets $\{\mathcal S_k\}$ preserve the relation assigned to each layer. ROPE connects a candidate in $\mathcal S_k$ only to candidates in a dependency layer $\mathcal S_r$, where $r\in\mathrm{Dep}(k)$. A connection also requires a shared entity, which binds the arguments of the two relation instances.

Shared entities are not equally selective. A frequent entity appears in more relation contexts, making its cross-layer bindings more likely to expand to unrelated candidates. ROPE uses corpus frequency $f(e)$ to approximate relation degree and set the connection budget:
\begingroup\small
\begin{equation}
\label{eq:frequency-aware-binding-budget}
B(e)
=
\mathrm{clip}
\left(
\left\lceil
\frac{\beta}{\sqrt{f(e)}}
\right\rceil,
B_{\min},
B_{\max}
\right).
\end{equation}
\endgroup

The binding between $s_i\in\mathcal S_k$ and $s_j\in\mathcal S_r$ is
\begingroup\fontsize{8.5}{9.5}\selectfont
\begin{equation}
\label{eq:cross-layer-entity-binding}
\begin{split}
(s_j,r)\xrightarrow{e}(s_i,k)
\Longleftrightarrow{}&
r\in\mathrm{Dep}(k),\\
&e\in\mathcal E(s_i)\cap\mathcal E(s_j),\quad
u(e)<B(e),
\end{split}
\end{equation}
\endgroup
Here $u(e)$ counts the connections already made through $e$. The budget decreases with frequency, so binding favors less frequent shared entities. Each candidate accepts at most $L_{\mathrm{fan}}$ earlier components. Connections follow allowed dependency layers, while candidates within a layer remain separate.

Valid cross-layer bindings are progressively merged along relation dependencies to form local evidence groups $G_m$. Comparison and multi-branch questions may produce separate local groups. As the query-level anchor, $\widehat{\mathcal E}^{q}$ joins groups that each contain a question entity:
\begingroup\fontsize{8.5}{9.5}\selectfont
\begin{equation}
\label{eq:question-anchored-group-merge}
G_a\sim_qG_b
\Longleftrightarrow
\left(\mathcal E(G_a)\cap\widehat{\mathcal E}^{q}\neq\emptyset\right)
\land
\left(\mathcal E(G_b)\cap\widehat{\mathcal E}^{q}\neq\emptyset\right).
\end{equation}
\endgroup

ROPE ranks groups by relation-layer coverage, the best rank in each layer, mean retrieval score, and group size. Groups that cover more question entities receive priority. As a final safeguard against excessive growth, ROPE keeps the top-$k$ sentences from each relation layer when a group exceeds its title or sentence cap.

\paragraph{\textit{From Evidence Groups to Answer Generation.}}

The top-$n$ groups are formatted as \texttt{[Group i]} blocks containing titles and evidence sentences. The answer model then combines these blocks with the question decomposition and the original question to generate the final answer.

\FloatBarrier
\section{Experiments}
\label{sec:experiments}

We evaluate ROPE along three axes—answer quality, retrieval under a fixed budget, and system cost—and use atomic ablations to attribute each result to its mechanism.

\subsection{Experimental Setup}
\label{sec:experiment-setup}

\paragraph{\textit{Datasets.}}
We use three multi-hop QA benchmarks. HotpotQA tests cross-document composition and comparison~\citep{yang2018hotpotqa}. 2WikiMultihopQA emphasizes cross-entity chains and multi-branch comparison~\citep{ho2020twiki}. MuSiQue contains long, sparse compositional chains~\citep{trivedi2022musique}. Following HippoRAG2~\citep{gutierrez2025hipporag2}, we randomly sample 1,000 questions from each dataset and use the same sample for all methods.

\paragraph{\textit{Baselines.}}
We compare four groups of methods. Direct uses GPT-4o-mini without retrieval\allowbreak{}\citep{openai2024gpt4omini}. Dense RAG is the standard dense baseline\allowbreak{}\citep{karpukhin2020dpr}, and IRCoT alternates retrieval with reasoning\allowbreak{}\citep{trivedi2023ircot}. The structured baselines include E$^2$GraphRAG\allowbreak{}\citep{zhao2025e2graphrag} as an efficiency-oriented reference, along with HippoRAG\allowbreak{}\citep{gutierrez2024hipporag}, GFM-RAG\allowbreak{}\citep{luo2025gfmrag}, HippoRAG2\allowbreak{}\citep{gutierrez2025hipporag2}, LinearRAG\allowbreak{}\citep{zhuang2026linearrag}, and G-Reasoner\allowbreak{}\citep{luo2026greasoner}. All retrieval methods use Qwen3-\allowbreak{}Embedding-\allowbreak{}0.6B\allowbreak{}\citep{zhang2025qwen3embedding}; all answer generation uses GPT-\allowbreak{}4o-\allowbreak{}mini.

\paragraph{\textit{Metrics.}}
Contain-Acc measures string containment, and LLM-Acc uses GPT-4o-mini to judge semantic equivalence. Because MuSiQue lacks native supporting-sentence labels, the main text uses supporting titles available across all three datasets: R@300 measures title recall within 300 tokens, and CR@300 requires all supporting titles. Sentence-level results appear in Appendix~\ref{app:sentence-fact-recall}. We also report retrieval latency, wall-clock time, and total tokens.

\paragraph{\textit{Implementation Details.}}
ROPE uses spaCy's \path{en_core_web_trf} to split sentences and extract entities, while GPT-4o-mini~\citep{openai2024gpt4omini} decomposes questions. The answer model reads the top-3 groups at temperature~0. Other methods follow public implementations. All runtimes are measured on one server. Unlisted settings are provided in the code.

\subsection{End-to-End Question Answering}
\label{sec:main-qa-results}

\begin{table}[t]
\centering
\small
\setlength{\tabcolsep}{1mm}
\begin{tabular}{@{}lrrrrrr@{}}
\toprule
& \multicolumn{2}{c}{Hotpot} & \multicolumn{2}{c}{2Wiki} & \multicolumn{2}{c}{MuSiQue} \\
\cmidrule(lr){2-3}\cmidrule(lr){4-5}\cmidrule(lr){6-7}
Method & \shortstack{Con-\\Acc} & \shortstack{LLM-\\Acc} & \shortstack{Con-\\Acc} & \shortstack{LLM-\\Acc} & \shortstack{Con-\\Acc} & \shortstack{LLM-\\Acc} \\
\midrule
Direct & 41.4 & 49.5 & 31.9 & 35.6 & 17.1 & 23.0 \\
Dense RAG & 65.3 & 74.3 & 54.1 & 58.3 & 33.6 & 39.9 \\
IRCoT & \underline{69.7} & 76.6 & 68.3 & 70.9 & 38.5 & 39.7 \\
\midrule
E$^2$Graph & 50.5 & 53.0 & 30.1 & 33.9 & 9.9 & 13.2 \\
HippoRAG & 60.5 & 68.3 & 66.2 & 67.4 & 29.5 & 32.0 \\
GFM-RAG & 65.7 & 72.1 & 71.3 & 69.9 & 33.1 & 36.9 \\
HippoRAG2 & 66.5 & 69.9 & 61.6 & 62.9 & 38.9 & 39.6 \\
LinearRAG & 65.2 & 67.2 & 69.9 & 63.7 & 30.9 & 34.9 \\
G-Reasoner & 68.2 & \underline{79.1} & \underline{75.6} & \underline{79.8} & \underline{40.6} & \underline{44.3} \\
\midrule
\textbf{ROPE} & \textbf{70.9} & \textbf{80.5} & \textbf{78.4} & \textbf{80.3} & \textbf{46.6} & \textbf{51.9} \\
\bottomrule
\end{tabular}
\caption{End-to-end results on three multi-hop QA datasets (\%). Best and second-best values are bold and underlined; ties are bold.}
\label{tab:main-qa-results}
\end{table}

\paragraph{\textit{Overall Results.}}
ROPE ranks first on every metric across all three benchmarks (Table~\ref{tab:main-qa-results}). Over the strongest baseline, ROPE raises average Contain-Acc from 61.5\% to 65.3\% and LLM-Acc from 67.7\% to 70.9\%; over Dense RAG, gains reach 5.6/6.2 Contain/LLM-Acc on HotpotQA, 24.3/22.0 on 2Wiki, and 13.0/12.0 on MuSiQue. The size of the gain scales with question complexity—smallest on HotpotQA's short bridges, larger on MuSiQue's long sequential chains, and largest on 2Wiki's parallel branches. The two sub-analyses below trace this pattern to the mechanisms that \emph{Relation-Driven Throughout} supplies at each stage.

\paragraph{\textit{Long-Chain Questions.}}
Compared with G-Reasoner, ROPE gains 2.7/1.4 Contain/LLM-Acc on HotpotQA and 6.0/7.6 on MuSiQue. The larger MuSiQue gain reflects the role of relation layers: they prevent distant-hop evidence—often a weak lexical match—from being displaced by earlier-hop matches, and shared-entity binding then carries them into assembly, forming a complete chain.

\paragraph{\textit{Branching Relation Questions.}}
On 2Wiki, ROPE gains 24.3 Contain-Acc over Dense RAG and 2.8 over G-Reasoner. Comparison questions require two branches that Dense RAG ranks together, letting the more similar one dominate the retrieved context; ROPE instead keeps branch-specific candidates. Beyond G-Reasoner's learned propagation, ROPE forms local chains through shared entities and joins branches through the question-level virtual relation—this post-retrieval cross-branch assembly explains its further gain.

\subsection{Retrieval under a Fixed Budget}
\label{sec:budgeted-retrieval}

Answer accuracy reflects both retrieval and generation. We therefore compare retrieval under a common 300-token budget. Since 94.5\% of ROPE's outputs across the three datasets already reach this length, a larger budget would let shorter outputs stop earlier and skew the comparison toward output length. Table~\ref{tab:budgeted-recall} reports R@300 and CR@300.

\begin{table}[t]
\centering
\small
\setlength{\tabcolsep}{0.25mm}
\begin{tabular*}{\columnwidth}{@{\extracolsep{\fill}}lcccccc@{}}
\toprule
& \multicolumn{2}{c}{Hotpot} & \multicolumn{2}{c}{2Wiki} & \multicolumn{2}{c}{MuSiQue} \\
\cmidrule(lr){2-3}\cmidrule(lr){4-5}\cmidrule(lr){6-7}
Method & R@300 & C@300 & R@300 & C@300 & R@300 & C@300 \\
\midrule
IRCoT & 86.00 & 75.50 & 84.10 & 64.50 & \underline{61.30} & \underline{32.80} \\
E$^2$Graph & 31.45 & 8.30 & 22.33 & 6.80 & 14.33 & 1.40 \\
HippoRAG & 66.20 & 43.80 & 71.70 & 41.30 & 48.64 & 15.20 \\
GFM-RAG & 82.65 & 70.50 & 80.70 & 59.20 & 54.98 & 26.70 \\
HippoRAG2 & 77.35 & 58.90 & 68.20 & 35.20 & 50.79 & 18.90 \\
LinearRAG & 17.35 & 4.00 & 20.00 & 8.00 & 11.28 & 1.50 \\
G-Reasoner & \underline{86.05} & \underline{75.60} & \underline{85.00} & \underline{68.30} & 53.27 & 24.10 \\
\textbf{ROPE} & \textbf{89.60} & \textbf{81.40} & \textbf{94.15} & \textbf{86.90} & \textbf{70.43} & \textbf{43.70} \\
\bottomrule
\end{tabular*}
\caption{Title-level evidence retrieval under a 300-token budget (\%). C@300 abbreviates CR@300.}
\label{tab:budgeted-recall}
\end{table}

\paragraph{\textit{Evidence Density and Chain Coverage.}}
ROPE achieves the best title-level R@300 and CR@300 on all three datasets (macro 84.73/70.67), and its sentence-level SF-R/SF-CR scores in Appendix~\ref{app:sentence-fact-recall} are also the best (74.56/54.68), showing the advantage is not limited to title hits. Sentence-level retrieval avoids spending the budget on surrounding passage text, and separate relation layers keep different hops from competing in one ranking, so evidence covers more hops rather than concentrating on one. Sentence-level delivery and relation-layer retrieval together preserve relations into delivery, raising density under the same budget. LinearRAG provides a contrasting case: its relatively long output chunks leave room for only a few candidates within 300 tokens, whereas ROPE fits far more.

\paragraph{\textit{Agreement with End-to-End Results.}}
MuSiQue's long chains mean one missing bridge breaks the entire evidence chain. IRCoT, the strongest baseline, carries relation clues from earlier reasoning into later retrieval. ROPE improves R@300 and CR@300 by 9.13 and 10.90 over IRCoT, and by 15.45 and 17.00 over the strongest KG-RAG baseline, aligning with its 7.6-point LLM-Acc gain over G-Reasoner. Despite different paradigms, IRCoT and ROPE both preserve relation constraints throughout retrieval.

On 2Wiki, this principle governs the complete assembly of parallel branches. ROPE exceeds G-Reasoner by 9.15 on R@300 and 18.60 on CR@300; the larger CR@300 gain shows that supporting evidence from different branches enters the budget together more often, directly supporting cross-branch assembly. Together, MuSiQue and 2Wiki show that relation constraints must persist throughout retrieval—along sequential chains and across parallel branches.

\subsection{Efficiency and Resource Cost}
\label{sec:efficiency-results}

Table~\ref{tab:efficiency-results} reports online query time, wall-clock time, and total tokens. Wall-clock time covers offline preprocessing and online execution. All methods use default settings.

\begin{table}[t]
\centering
\small
\setlength{\tabcolsep}{1mm}
\begin{tabular}{lrrrr}
\toprule
Method & Online (s/q) & L-Acc & Wall (s) & Tokens (M) \\
\midrule
IRCoT & 4.4730 & 62.4 & 5,318 & \underline{5.176} \\
E$^2$Graph & \underline{0.3108} & 33.4 & 22,620 & 6.869 \\
HippoRAG & 1.9676 & 55.9 & 7,375 & 12.324 \\
GFM-RAG & 0.4440 & 59.6 & 6,135 & 12.322 \\
HippoRAG2 & 3.8712 & 57.5 & 11,123 & 15.249 \\
LinearRAG & 0.5170 & 55.3 & \textbf{2,369} & 5.681 \\
G-Reasoner & 1.8545 & \underline{67.7} & 13,043 & 12.477 \\
\textbf{ROPE} & \textbf{0.2623} & \textbf{70.9} & \underline{2,617} & \textbf{4.144} \\
\bottomrule
\end{tabular}
\caption{Quality and cost, equally averaged over three 1,000-question datasets. Online denotes query time and L-Acc denotes LLM-Acc. Lower cost is better.}
\label{tab:efficiency-results}
\end{table}

\begin{figure}[!htbp]
\centering
\includegraphics[width=0.85\columnwidth]{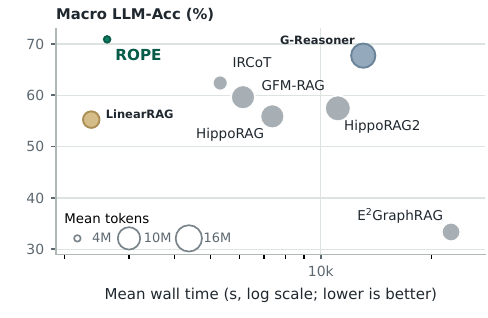}
\caption{Overall quality--cost trade-off, equally averaged across three multi-hop QA benchmarks; upper-left is better.}
\label{fig:quality-cost-pareto}
\end{figure}

\paragraph{\textit{Query Latency and End-to-End Runtime.}}
Relation-driven parallel queries and deterministic assembly let ROPE bypass intermediate answers. It therefore has the lowest online time, at 0.2623 seconds per question. IRCoT, in contrast, spends 4.4730 seconds per question online, because it performs intermediate reasoning for every question. For the full pipeline, ROPE takes 2,617 seconds, including offline sentence indexing and relation anchoring.

\paragraph{\textit{Quality--Cost Trade-off.}}
Figure~\ref{fig:quality-cost-pareto} shows the aggregate quality--cost trade-off. ROPE has the highest macro LLM-Acc (70.9\%) and lowest token use (4.144M), with wall-clock time second only to LinearRAG.

G-Reasoner is closest to ROPE in macro accuracy. ROPE improves LLM-Acc by 3.2 points, runs 4.98$\times$ faster, and uses 66.8\% fewer tokens. Compared with LinearRAG, it gains 15.6 LLM-Acc points and uses 27.1\% fewer tokens, at a 10.4\% increase in wall-clock time. Against all remaining baselines, ROPE simultaneously achieves higher LLM-Acc, lower wall-clock time, and lower token consumption.

\FloatBarrier
\subsection{Ablation Analysis}
\label{sec:controlled-connectivity-ablation}

 We ablate summary-anchor identity completion, question-driven cross-branch assembly, and the frequency-aware connection budget to isolate their corresponding stages in \emph{Relation-Driven Throughout}, keeping all other settings fixed.

Ablations report CR over the union of all output groups and LLM-Acc. CR uses the success criterion defined above, but without a token cutoff, to measure whether the full output contains a complete chain.

\begin{table}[t]
\centering
\small
\setlength{\tabcolsep}{1mm}
\begin{tabular}{lccc}
\toprule
Setting & Hotpot & 2Wiki & MuSiQue \\
\midrule
Full & \textbf{86.80/80.50} & \textbf{93.50/80.30} & \textbf{56.20/51.90} \\
w/o Title Anchor & 78.50/73.40 & 68.70/63.40 & 51.50/46.00 \\
w/o Query Assembly & 78.60/77.00 & 70.70/61.80 & 52.50/47.60 \\
w/o Frequency Budget & 69.60/74.20 & 42.10/46.50 & 39.50/41.30 \\
\bottomrule
\end{tabular}
\caption{Atomic ablations (\%; CR/LLM-Acc).}
\label{tab:controlled-connectivity-main}
\end{table}

\begin{figure}[!htbp]
\centering
\includegraphics[width=\columnwidth]{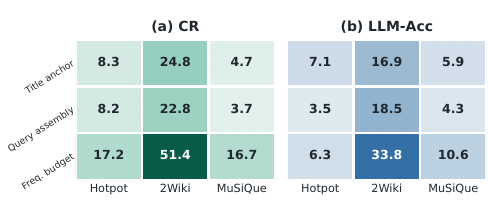}
\caption{Performance loss from each ablation (CR/LLM-Acc points; darker colors show larger drops).}
\label{fig:atomic-ablation-heatmap}
\end{figure}

Figure~\ref{fig:atomic-ablation-heatmap} visualizes the drop from the full model for each ablation, as reported in Table~\ref{tab:controlled-connectivity-main}. Every removal lowers both metrics on all datasets.

\paragraph{\textit{Title Anchor.}}
Removing summary anchors lowers average CR by 12.60 points and LLM-Acc by 9.97 points. The decline in both metrics shows that preserving relation semantics alone is insufficient: when pronouns or omitted subjects hide arguments, retrieved instances cannot bind across sentences. Corpus-side relation organization must therefore recover bindable arguments, not just preserve relations.

\paragraph{\textit{Query Assembly.}}
Removing question-driven assembly lowers CR and LLM-Acc by 22.80 and 18.50 points on 2Wiki, where comparison questions are common. Without query-level anchors, locally connected branch evidence often remains in separate groups. Question relations must therefore guide post-retrieval cross-branch assembly, not only query generation. Appendix~\ref{app:flat-union-assembly} further confirms the importance of relation-guided retrieval and assembly for complete-chain recovery.

\paragraph{\textit{Frequency Budget.}}
Removing the frequency-aware budget expands the P95 pre-compression group size from 103 to 1,044. Average CR and LLM-Acc fall by 28.43 and 16.90 points, and 2Wiki CR falls by 51.40 points. Frequent entities pull unrelated relation instances into the same group. Subsequent top-$k$ compression can then remove bridge evidence. The frequency-aware budget limits these incorrect merges and protects complete chains. All three ablations reduce complete-chain recall. Each removes a locus of relation persistence—corpus, question, or assembly—and the combined evidence validates Relation-Driven Throughout as the source of the gains.

\subsection{Cross-Axis Synthesis}
\label{sec:experiment-summary}
Across all three axes—answer quality, fixed-budget retrieval, and system cost—every gain traces to one property: relations
persisting throughout retrieval. The joint evidence validates \emph{Relation-Driven Throughout} as a pipeline-level  design principle, not merely a mechanism inside ROPE.

\section{Future Work and Limitations}
\label{sec:future-work}

ROPE has two limitations. First, its retrieval procedure targets multi-hop relation instances, and we evaluate it only on multi-hop QA. Future work will add a lightweight path for single-hop questions and choose the retrieval procedure based on question structure. Second, broad relations and frequent entities can still produce large evidence groups. Compression may then remove bridge evidence. Future work will combine entity and relation signals when limiting connections and preserve chain structure during compression.

\section{Conclusion}
\label{sec:conclusion}

We introduced \emph{Relation-Driven Throughout} and implemented it as ROPE. ROPE preserves and anchors corpus relations, retrieves relation instances in parallel, then assembles them under dependency and selectivity constraints. Across three benchmarks, it improves answer quality, evidence density, and complete-chain coverage at low latency and token cost. Ablations show that relation anchoring, cross-branch assembly, and selective connection each protect chain integrity. By maintaining relational structure throughout retrieval, ROPE spends the limited context budget on compact evidence that supports multi-hop reasoning.

\section*{Generative AI Use Statement}
Generative AI tools were used for language polishing and the preparation of conceptual illustrations.

\section*{Acknowledgments}
We thank the anonymous reviewers for their valuable and constructive comments.
This work was supported by the National Natural Science Foundation of China (Grant No.~62227809) and the Fundamental and Interdisciplinary Disciplines Breakthrough Plan of the Ministry of Education of China (Grant No.~JYB2025XDXM108).

\bibliography{rope_references}
\onecolumn
\newcommand{\ropeappendixfrequencyfigure}{rope-frequency-budget.pdf}
\newcommand{\CompactTableWidth}{0.78\textwidth}
\newcommand{\WideTableWidth}{0.94\textwidth}
\captionsetup[table]{width=\textwidth}
\captionsetup[longtable]{width=\textwidth,position=bottom}
\setlength{\tabcolsep}{4pt}
\renewcommand{\arraystretch}{1.0}
\setlength{\textfloatsep}{8pt plus 2pt minus 2pt}
\setlength{\intextsep}{8pt plus 1pt minus 1pt}
\setlength{\floatsep}{8pt plus 2pt minus 2pt}
\setlength{\abovecaptionskip}{4pt}
\setlength{\belowcaptionskip}{0pt}
\setcounter{topnumber}{4}
\setcounter{bottomnumber}{3}
\setcounter{totalnumber}{6}
\renewcommand{\topfraction}{0.92}
\renewcommand{\bottomfraction}{0.85}
\renewcommand{\textfraction}{0.08}
\renewcommand{\floatpagefraction}{0.78}

\setcounter{secnumdepth}{1}
\raggedbottom
\begin{flushleft}
{\LARGE\bfseries Appendix}
\end{flushleft}
\vspace{8pt}

\appendix

\section{Sentence-Level Evidence Recall}
\label{app:sentence-fact-recall}

Under the 300-token evidence-body budget, SF-R averages recall over gold supporting sentences, while SF-CR requires all such sentences. This fixed-budget analysis uses ROPE's three-group input, matching the main-paper evaluation. HotpotQA and 2Wiki use native labels. For MuSiQue, GPT-4o-mini selects a minimal supporting set from gold paragraphs without seeing retrieval outputs. A total of 989 of 1,000 questions pass validation. The submitted code package includes the annotation labels and complete ROPE workflow.

\begin{center}
\begingroup
\small
\begin{tabular*}{\WideTableWidth}{@{\extracolsep{\fill}}lrrrrrrrr@{}}
\toprule
& \multicolumn{2}{c}{Hotpot} & \multicolumn{2}{c}{2Wiki} & \multicolumn{2}{c}{MuSiQue} & \multicolumn{2}{c}{Macro} \\
\cmidrule(lr){2-3}\cmidrule(lr){4-5}\cmidrule(lr){6-7}\cmidrule(lr){8-9}
Method & SF-R & SF-C & SF-R & SF-C & SF-R & SF-C & SF-R & SF-C \\
\midrule
IRCoT & \textbf{82.25} & \textbf{65.30} & 79.39 & 56.20 & \underline{53.44} & \underline{30.23} & \underline{71.69} & \underline{50.58} \\
E$^2$Graph & 30.31 & 7.60 & 21.30 & 6.40 & 9.86 & 1.72 & 20.49 & 5.24 \\
HippoRAG & 63.37 & 38.70 & 68.66 & 37.00 & 37.49 & 11.02 & 56.51 & 28.91 \\
GFM-RAG & 77.78 & 60.93 & 75.87 & 53.00 & 43.25 & 20.42 & 65.63 & 44.78 \\
HippoRAG2 & 74.11 & 52.60 & 65.42 & 31.10 & 42.33 & 16.89 & 60.62 & 33.53 \\
LinearRAG & 13.57 & 1.90 & 14.20 & 3.60 & 8.46 & 1.52 & 12.08 & 2.34 \\
G-Reasoner & 81.27 & \underline{65.20} & \underline{79.78} & \underline{59.80} & 43.95 & 20.53 & 68.33 & 48.51 \\
\textbf{ROPE} & \underline{81.72} & 63.80 & \textbf{84.86} & \textbf{68.80} & \textbf{57.09} & \textbf{31.45} & \textbf{74.56} & \textbf{54.68} \\
\bottomrule
\end{tabular*}
\captionof{table}{Sentence-level SF-R/SF-CR at 300 tokens (\%).}
\label{tab:sentence-fact-recall}
\endgroup
\end{center}

ROPE leads macro SF-R/SF-CR by 2.87/4.10 points over IRCoT and is best on both metrics for 2Wiki and MuSiQue. IRCoT remains slightly ahead on HotpotQA, whose chains are typically shorter. More importantly, the best macro SF-CR shows that ROPE places every sentence needed for a complete chain within the same limited budget more often. Relations guide sentence-level preservation, layered discovery, and dependency-aware assembly, turning local sentence hits into complete evidence chains.

\section{Assembly in Relation-Driven Retrieval}
\label{app:flat-union-assembly}

We chose top-15 and top-40 to closely match Full ROPE's average number of unique retrieved titles, controlling output quantity in both comparisons. Flat-15 flattens identical layer candidates. Direct-40 runs one global retrieval over the same sentence index and encoder. Table~\ref{tab:flat-union-assembly-ablation} reports title R/CR for 1,000 questions per dataset.

\begin{center}
\begingroup
\small
\begin{tabular*}{\CompactTableWidth}{@{\extracolsep{\fill}}lrrr@{}}
\toprule
Data & Full & Flat-15 & Direct-40 \\
\midrule
Hotpot & \textbf{93.00/86.80} & 86.05/72.40 & 90.90/82.20 \\
2Wiki & \textbf{97.23/93.50} & 71.65/41.40 & 76.08/50.00 \\
MuSiQue & \textbf{78.71/56.20} & 70.02/38.10 & 73.83/44.20 \\
Macro & \textbf{89.64/78.83} & 75.91/50.63 & 80.27/58.80 \\
\bottomrule
\end{tabular*}
\captionof{table}{Title R/CR for the assembly controls (\%). Macro values are computed before dataset-level rounding.}
\label{tab:flat-union-assembly-ablation}
\endgroup
\end{center}

Against Flat-15, Full ROPE improves macro R/CR by 13.73/28.20 points, with gaps of 25.58/52.10 points on 2Wiki. Because they use identical per-layer candidates, the difference isolates assembly: inter-layer round-robin merely alternates local hits from different relation layers, and its ranking scores reflect only candidate-to-relation similarity, without entity signals. Only dependency constraints and entity binding connect these otherwise independent hits into evidence chains that satisfy the question structure. Because CR measures complete-chain coverage and improves substantially more than R, this result further shows that assembly does not simply format retrieved items. It uses entity constraints to connect dispersed local relation instances into complete evidence chains.

Against Direct-40, Full ROPE improves macro R/CR by 9.37/20.03 points, and by 21.15/43.50 points on 2Wiki. Direct retrieval comes close on HotpotQA's shorter chains but often misses complete parallel branches. Flat-15 even trails Direct-40 on average. Decomposition and layered retrieval alone are therefore insufficient: relations must organize both candidate discovery and connection throughout retrieval.

Although the preceding controls approximately match output scale by title count, the retained sentence lengths and total evidence-body sizes still differ across methods. R/CR over the complete outputs therefore cannot rule out the effect of total evidence volume. To test the assembly gain under a matched evidence-body token budget, we apply the same entity-bridge packing to every method and then impose a common budget on the packed sentence stream. Direct-40 is first restricted to the top 40 sentences in its global retrieval ranking. Table~\ref{tab:fixed-budget-assembly-controls} thus evaluates evidence delivery under matched token budgets and common serialization and truncation rules, rather than differences inherited from saved sentence orders.

\begin{table}[H]
\centering
\small
\begin{tabular*}{\CompactTableWidth}{@{\extracolsep{\fill}}llrr@{}}
\toprule
Dataset & Setting & R/CR@100 & R/CR@300 \\
\midrule
HotpotQA & \textbf{Full} & \textbf{76.60/59.00} & \textbf{89.60/81.40} \\
& Flat-15 & 72.05/48.60 & 83.90/68.90 \\
& Direct-40 & 74.25/52.70 & 87.35/75.90 \\
\midrule
2Wiki & \textbf{Full} & \textbf{76.15/49.70} & \textbf{94.15/86.90} \\
& Flat-15 & 64.78/30.10 & 70.73/39.70 \\
& Direct-40 & 66.85/34.00 & 73.95/45.90 \\
\midrule
MuSiQue & \textbf{Full} & \textbf{56.15/24.30} & \textbf{70.43/43.70} \\
& Flat-15 & 50.62/14.20 & 62.94/28.30 \\
& Direct-40 & 51.67/16.40 & 65.45/32.70 \\
\bottomrule
\end{tabular*}
\caption{Fixed-budget title R/CR (\%) under a common entity-bridge packing policy.}
\label{tab:fixed-budget-assembly-controls}
\end{table}

Full leads both controls at both budgets on every dataset, and all paired 95\% bootstrap intervals for the Full-minus-control differences exclude zero. At 300 tokens, Full exceeds Flat-15 by 5.70/12.50 R/CR points on HotpotQA, 23.42/47.20 on 2Wiki, and 7.49/15.40 on MuSiQue. The corresponding gains over Direct-40 are 2.25/5.50, 20.20/41.00, and 4.98/11.00 points. Full ROPE remains consistently ahead under common packing and matched token budgets, showing that the gain does not arise from longer outputs or saved sentence order. Dependency constraints and entity binding instead increase the density of supporting evidence in the output, allowing the same token budget to contain more mutually connected supporting titles. For both controls, the CR gain exceeds the R gain on every dataset, further indicating that structured assembly primarily increases the probability that a complete evidence chain is retained within the same budget rather than merely adding isolated supporting titles.

\section{Title-Level Evidence Recall across Context Budgets}
\label{sec:budgeted-title-recall}

\subsection{Metrics and Fixed-Budget Results}

Let $G_i$ be the set of unique supporting titles for question $i$, and let $\widehat G_i(T)$ be the titles recalled within an evidence-body budget of $T$ tokens. For each dataset of $N=1{,}000$ questions, we report
\begin{equation}
\mathrm{R@}T=\frac{100}{N}\sum_{i=1}^{N}
\frac{|G_i\cap\widehat G_i(T)|}{|G_i|},
\qquad
\mathrm{CR@}T=\frac{100}{N}\sum_{i=1}^{N}
\mathbf{1}[G_i\subseteq\widehat G_i(T)].
\end{equation}
Thus, R measures average supporting-title coverage, whereas CR requires every unique supporting title for a question to be recalled. The gap between the two distinguishes isolated title hits from complete-chain delivery: a method can attain high R while still omitting one branch or hop on many questions. Evidence bodies are tokenized with \texttt{tiktoken:o200k\_base}. Titles and group labels do not consume the budget. A title is counted when its evidence unit starts before the cutoff. If a method produces fewer than $T$ tokens, its complete available output is used.

\begin{figure}[H]
\centering
\includegraphics[width=0.98\textwidth]{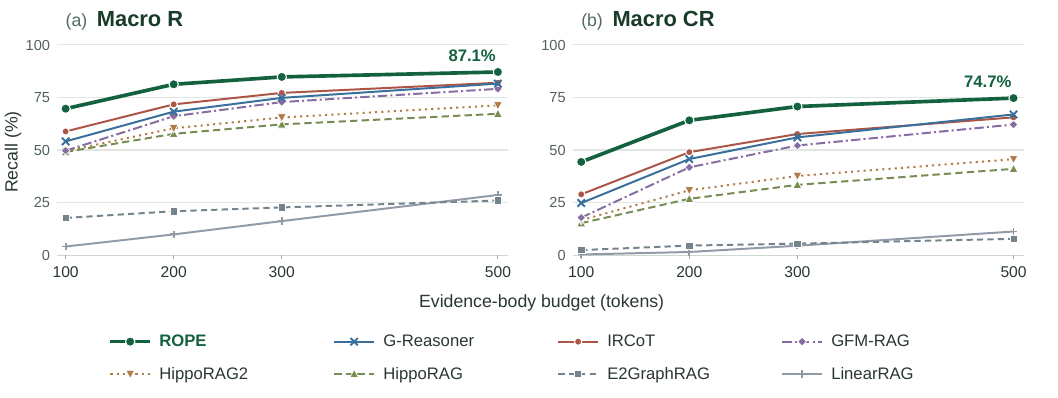}
\caption{Macro title-level R and CR across the three datasets as the evidence-body budget varies. ROPE leads at every cutoff, showing that the relative conclusion is stable across evidence budgets.}
\label{fig:budget-recall-trends-supp}
\end{figure}

\begin{table}[H]
\centering
\small
\begin{tabular*}{\WideTableWidth}{@{\extracolsep{\fill}}lrrrr@{}}
\toprule
Method & \multicolumn{4}{c}{Evidence-body budget $T$ (tokens)} \\
\cmidrule(l){2-5}
 & 100 & 200 & 300 & 500 \\
\midrule
\multicolumn{5}{@{}l}{\textit{HotpotQA}} \\
IRCoT & \underline{66.20 / 39.00} & \underline{81.70 / 67.50} & 86.00 / 75.50 & 88.95 / 80.70 \\
E$^2$GraphRAG & 24.05 / 2.80 & 28.65 / 6.70 & 31.45 / 8.30 & 37.05 / 12.20 \\
HippoRAG & 50.25 / 19.10 & 60.35 / 34.90 & 66.20 / 43.80 & 71.65 / 51.90 \\
GFM-RAG & 54.75 / 26.20 & 75.35 / 58.70 & 82.65 / 70.50 & 88.00 / 79.00 \\
HippoRAG2 & 55.55 / 25.40 & 70.85 / 48.90 & 77.35 / 58.90 & 83.50 / 69.10 \\
LinearRAG & 4.40 / 0.20 & 10.45 / 1.00 & 17.35 / 4.00 & 31.85 / 11.60 \\
G-Reasoner & 61.05 / 33.50 & 78.55 / 63.40 & \underline{86.05 / 75.60} & \textbf{91.60 / 85.10} \\
\textbf{ROPE} & \textbf{76.60 / 59.00} & \textbf{86.95 / 76.60} & \textbf{89.60 / 81.40} & \underline{91.50 / 84.50} \\
\addlinespace[2pt]
\multicolumn{5}{@{}l}{\textit{2WikiMultihopQA}} \\
IRCoT & \underline{64.18 / 32.30} & 77.50 / 52.30 & 84.10 / 64.50 & 90.08 / 76.70 \\
E$^2$GraphRAG & 18.20 / 3.60 & 20.80 / 5.60 & 22.33 / 6.80 & 24.98 / 9.40 \\
HippoRAG & 56.93 / 20.30 & 66.83 / 33.10 & 71.70 / 41.30 & 77.95 / 53.10 \\
GFM-RAG & 55.95 / 18.40 & 73.03 / 45.30 & 80.70 / 59.20 & 88.75 / 75.00 \\
HippoRAG2 & 55.10 / 16.80 & 64.48 / 29.50 & 68.20 / 35.20 & 72.68 / 42.50 \\
LinearRAG & 5.23 / 0.50 & 12.28 / 2.90 & 20.00 / 8.00 & 36.45 / 18.90 \\
G-Reasoner & 62.75 / 29.80 & \underline{77.78 / 53.10} & \underline{85.00 / 68.30} & \underline{92.58 / 84.00} \\
\textbf{ROPE} & \textbf{76.15 / 49.70} & \textbf{90.73 / 78.20} & \textbf{94.15 / 86.90} & \textbf{96.38 / 91.80} \\
\addlinespace[2pt]
\multicolumn{5}{@{}l}{\textit{MuSiQue}} \\
IRCoT & \underline{46.06 / 15.50} & \underline{55.86 / 27.10} & \underline{61.30 / 32.80} & \underline{66.84 / 39.10} \\
E$^2$GraphRAG & 10.88 / 0.90 & 13.23 / 1.40 & 14.33 / 1.40 & 15.98 / 1.80 \\
HippoRAG & 40.00 / 6.30 & 45.93 / 12.40 & 48.64 / 15.20 & 52.01 / 18.10 \\
GFM-RAG & 38.30 / 9.00 & 49.81 / 21.30 & 54.98 / 26.70 & 60.45 / 32.30 \\
HippoRAG2 & 37.76 / 7.80 & 45.65 / 14.20 & 50.79 / 18.90 & 57.51 / 25.30 \\
LinearRAG & 2.78 / 0.30 & 6.93 / 0.70 & 11.28 / 1.50 & 17.57 / 3.30 \\
G-Reasoner & 38.45 / 11.10 & 48.34 / 20.60 & 53.27 / 24.10 & 60.48 / 31.60 \\
\textbf{ROPE} & \textbf{56.15 / 24.30} & \textbf{66.00 / 37.50} & \textbf{70.43 / 43.70} & \textbf{73.34 / 47.70} \\
\bottomrule
\end{tabular*}
\caption{Fixed-budget title-level recall (\%). Each cell reports R@T / CR@T. Bold and underline mark the best and second-best results within each dataset and budget. All methods use the same tokenizer, evidence-body scope, and cutoff policy.}
\label{tab:fixed-budget-recall-supp}
\end{table}

Figure~\ref{fig:budget-recall-trends-supp} shows the macro trends from 100 to 500 tokens, and Table~\ref{tab:fixed-budget-recall-supp} reports the results by dataset. ROPE achieves the highest macro-average R and CR at all four budgets. At 100 tokens, ROPE exceeds the strongest baseline by 10.82 R points and 15.40 CR points. Because the baselines organize retrieval results at article granularity, some supporting evidence appears later in their output sequences. As the budget increases, this evidence is progressively included in the evaluated span, and the margin narrows. This trend reflects the role of sentence-level relation retrieval and controlled assembly in ROPE: sentence-level retrieval avoids surrounding article text, and separate relation layers prevent evidence for different hops from competing in a single ranking. Dependency constraints, entity binding, and selectivity control then organize scattered local hits into compact evidence groups with minimal noise. Consequently, ROPE maintains greater complete-chain coverage and a higher density of supporting evidence across budgets, showing that relation-driven retrieval and structured assembly remain effective across cutoff positions.

\subsection{Budget Availability}

To distinguish output-length availability from complete recall, we use $\mathrm{Cov.}@T$ for the fraction of questions whose actual ROPE evidence body contains at least $T$ tokens. When the QA input ends before the nominal budget, evaluation consumes the entire available QA input. Read jointly with R and CR, $\mathrm{Cov.}@T$ separates stopping length from the concentration of supporting evidence.

\begin{table}[H]
\centering
\small
\begin{tabular*}{\CompactTableWidth}{@{\extracolsep{\fill}}lrrrr@{}}
\toprule
Dataset & Cov.@100 & Cov.@200 & Cov.@300 & Cov.@500 \\
\midrule
HotpotQA & 99.9 & 99.1 & 97.7 & 92.3 \\
2WikiMultihopQA & 99.7 & 95.3 & 87.6 & 69.7 \\
MuSiQue & 100.0 & 99.4 & 98.1 & 91.2 \\
\bottomrule
\end{tabular*}
\caption{ROPE output-budget availability (\%): the fraction of questions whose evidence body reaches each token budget.}
\label{tab:rope-output-coverage}
\end{table}

Across the three datasets, 94.5\% of ROPE outputs exceed 300 tokens, so the 300-token evaluation imposes an effective budget on nearly all questions. ROPE produces its shortest outputs on 2Wiki, yet still reaches 96.38 R and 91.80 CR at 500 tokens. This shows that shorter outputs can retain high recall when evidence density is high. ROPE organizes related evidence into a small number of groups and delivers individual sentences rather than full passages, allowing the same context budget to contain more supporting evidence.

\section{Complete-Chain Consolidation within Evidence Groups}
\label{app:dataset-chain-analysis}

The top-3 retrieval output shows whether ROPE assembles a complete title chain inside one evidence group or only across multiple groups. Top-1 group CR evaluates the first group alone. Any-single-group CR allows the complete chain to occur in any one group. Output-union CR evaluates the union of these three groups. For union-complete questions, Table~\ref{tab:group-chain-consolidation} further reports the minimum number of groups needed to cover all supporting titles.

\begin{table}[H]
\centering
\small
\begin{tabular*}{\CompactTableWidth}{@{\extracolsep{\fill}}lrrrr@{}}
\toprule
Dataset & Top-1 group CR & Any single-group CR & Output-union CR & Minimum groups: 1/2/3 \\
\midrule
HotpotQA & 82.90 & 84.40 & 86.80 & 97.24/2.76/0.00 \\
2Wiki & 92.90 & 92.90 & 93.50 & 99.36/0.64/0.00 \\
MuSiQue & 48.80 & 51.40 & 56.20 & 91.46/8.54/0.00 \\
\bottomrule
\end{tabular*}
\caption{Complete-chain consolidation within evidence groups (\%). The final column is conditioned on output-union-complete questions.}
\label{tab:group-chain-consolidation}
\end{table}

By dataset, among questions whose output union contains a complete chain, 97.24\% on HotpotQA, 99.36\% on 2Wiki, and 91.46\% on MuSiQue require only one evidence group to cover all supporting titles. Accordingly, adding the other groups beyond the best single group raises CR by only 2.40, 0.60, and 4.80 points, respectively. The somewhat larger marginal gain on MuSiQue is consistent with its longer evidence chains occasionally spanning two local assemblies. No union-complete question in any dataset requires three groups. Overall, in the vast majority of successful retrievals, ROPE consolidates the complete evidence chain into one structurally coherent group rather than relying on the union of multiple groups for complete coverage. The remaining groups provide only limited supplementary coverage.

\section{End-to-End Execution}
\label{app:method-formalization}

Algorithm~\ref{alg:rope-end-to-end} summarizes the complete execution order. Corpus organization is performed once offline. The remaining steps run for each question.

\begin{algorithm}[H]
\caption{ROPE end-to-end retrieval and answering}
\label{alg:rope-end-to-end}
\small
\begin{algorithmic}[1]
\Require Corpus $\mathcal D$, question $q$, encoder $\mathbf h$, frozen budgets and thresholds
\Ensure Ranked evidence groups $G_{1:3}$ and answer $a$
\Statex \textbf{Offline corpus organization}
\ForAll{passages $(t_p,d_p)\in\mathcal D$}
    \State Split $d_p$ into sentences and extract normalized sentence/title entities.
    \State Add valid title anchors and accepted contextual aliases to each sentence interface $\mathcal E(s)$.
    \State Encode the title--sentence text and store its sentence record.
\EndFor
\State Build the implicit relation index $\mathcal R$ and entity frequencies $f(e)$.
\Statex \textbf{Online retrieval and answering}
\State Obtain $Q(q)=\{(q_k,\mathrm{Dep}(k),y_k)\}_{k=1}^{K}$ in one decomposition call.
\State Apply spaCy NER and name normalization to mentions in $q$ and match unique title aliases in $q$ and all $q_k$ to form $\widehat{\mathcal E}^{q}$.
\ForAll{relation queries $q_k$ \textbf{in parallel}}
    \State For aggregation, set $N_k=0$. Otherwise, choose $N_{\mathrm{small}}$ or $N_{\mathrm{large}}$ by placeholder presence.
    \State Retrieve the independent relation layer $\mathcal S_k=\mathrm{Top}_{N_k}(\mathbf h(q_k)^\top\mathbf h(s))$.
    \State Apply unique-identity passage completion to each nonempty $\mathcal S_k$.
\EndFor
\State Initialize local components from the retrieved relation layers.
\ForAll{layers $k$ in dependency order}
    \State Bind candidates only to dependency layers through shared entities under $B(e)$ and fan-out limits.
    \State Merge accepted bindings into local evidence groups.
\EndFor
\State Join compatible branches through $\widehat{\mathcal E}^{q}$ and rank the resulting groups.
\State Compress any oversized group by retaining the top sentences from each relation layer.
\State Select and format $G_{1:3}$ as \texttt{[Group i]} evidence blocks.
\State $a\gets\mathrm{AnswerLLM}(G_{1:3},Q(q),q)$. Parse the text after \texttt{Answer:}.
\State \Return $G_{1:3},a$
\end{algorithmic}
\end{algorithm}

\Needspace{7\baselineskip}
\section{Additional Ablations and Frequency-Budget Sensitivity}
\label{app:ablation-factorials}

All analyses in this section use the frozen final retrieval builder and the same 1,000 questions per dataset. Recall is question-macro supporting-title Recall, and intervals come from 5,000 paired bootstrap samples over questions.

\subsection{Additional Single-Mechanism Ablations: Recall and Assembly Controls}
\label{app:atomic-ablations}

Table~\ref{tab:app-atomic-ablations} focuses on four auxiliary controls that directly instantiate the retrieval and assembly operations described in the main paper. Each row disables one mechanism in Full and reruns retrieval. Effects are Full minus Off, so a positive value indicates that the mechanism improves Recall.

\begin{table}[H]
\centering
\small
\begin{tabular*}{\WideTableWidth}{@{\extracolsep{\fill}}llrr@{}}
\toprule
Dataset & Mechanism disabled & Recall Full/Off & Effect [95\% CI] \\
\midrule
HotpotQA & Placeholder-aware retrieval budget & 93.00 / 92.35 & 0.65 [0.30, 1.05] \\
& Entity-to-title bridge & 93.00 / 92.25 & 0.75 [0.40, 1.15] \\
& Intra-layer suppression & 93.00 / 83.20 & 9.80 [8.45, 11.10] \\
& Anchor-aware group priority & 93.00 / 92.15 & 0.85 [0.40, 1.35] \\
\midrule
2WikiMultihopQA & Placeholder-aware retrieval budget & 97.23 / 96.05 & 1.18 [0.75, 1.65] \\
& Entity-to-title bridge & 97.23 / 95.50 & 1.73 [1.23, 2.25] \\
& Intra-layer suppression & 97.23 / 70.60 & 26.63 [25.08, 28.13] \\
& Anchor-aware group priority & 97.23 / 96.88 & 0.35 [0.05, 0.75] \\
\midrule
MuSiQue & Placeholder-aware retrieval budget & 78.71 / 77.88 & 0.83 [0.36, 1.33] \\
& Entity-to-title bridge & 78.71 / 77.39 & 1.32 [0.88, 1.79] \\
& Intra-layer suppression & 78.71 / 66.89 & 11.82 [10.33, 13.38] \\
& Anchor-aware group priority & 78.71 / 77.56 & 1.15 [0.73, 1.62] \\
\bottomrule
\end{tabular*}
\caption{Additional single-mechanism retrieval ablations. Recall and effects are percentages and percentage points.}
\label{tab:app-atomic-ablations}
\end{table}

\paragraph{Recall allocation and repair.}
The placeholder-aware retrieval budget improves Recall by 0.65--1.18 points across the three datasets, supporting the allocation used in parallel relation recall. A query with bound entities contains both an explicit entity anchor and relation semantics, so a narrow candidate range is sufficient to locate the answer-bearing sentence precisely. Increasing its budget mainly introduces candidates unrelated to the current relation step. A query with an unresolved placeholder lacks such an entity anchor and therefore receives broader coverage to recover the answer-bearing sentence, expose the entity to be bound, and support subsequent dependency-aware assembly. The entity-to-title bridge adds 0.75--1.73 Recall points, repairing specific local recall gaps in a manner consistent with the main paper's entity-guided passage completion step.

\paragraph{Relation-constrained assembly.}
Intra-layer suppression has the largest effect among these controls: removing it reduces Recall by 9.80, 26.63, and 11.82 points on HotpotQA, 2Wiki, and MuSiQue, respectively. Sentences within one relation layer are alternative candidates for the same step, rather than successive steps in a chain. Keeping them separate preserves valid cross-layer binding without treating competing same-step candidates as dependencies. Anchor-aware group priority contributes a further 0.35--1.15 Recall points, consistent with its role in determining which connected groups receive output priority.

Together, these ablations validate the continuous role of relation structure from candidate discovery to evidence assembly. Relation-aware budgets and entity-guided local completion protect recall coverage. Membership in the same relation layer marks candidates as alternatives for one question step, while cross-layer dependencies specify which candidates may bind through entities as adjacent steps. The largest loss after disabling intra-layer suppression is especially diagnostic: once same-step alternatives are no longer distinguished from cross-layer dependencies, locally relevant sentences are incorrectly merged into evidence chains. Relation layers are therefore not merely containers for parallel retrieval but typed constraints that carry relation roles from recall into assembly. The gain comes from connections governed by the question's relation structure, rather than from increasing candidate count or allowing unconstrained graph connectivity.

\subsection{Frequency-Budget Sweep}
\label{app:frequency-budget-sweep}

\begin{figure}[H]
\centering
\includegraphics[width=0.94\textwidth]{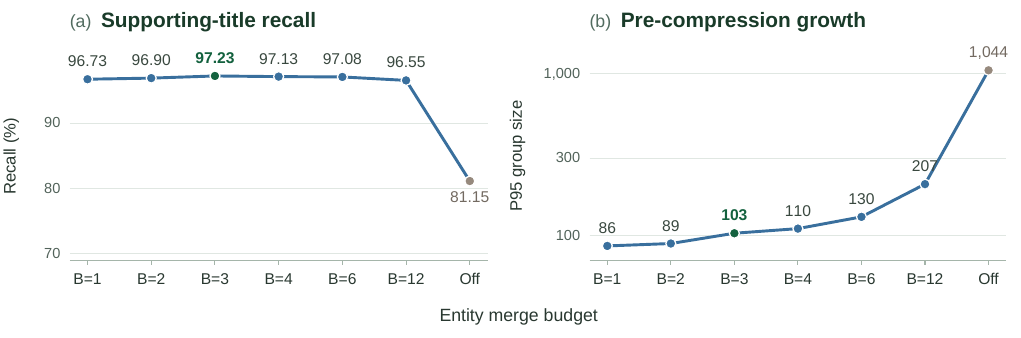}
\caption{Frequency-budget sensitivity and the coverage--growth trade-off on 2WikiMultihopQA. (a) Supporting-title Recall under each budget. (b) P95 maximum evidence-group size before final compression, with a logarithmic vertical axis.}
\label{fig:frequency-budget-sensitivity}
\end{figure}

We further analyze connection-suppression strength on 2WikiMultihopQA by sweeping $B\in\{1,2,3,4,6,12\}$ and including a fully disabled endpoint. $B$ sets both the base and upper bound in the budget formula. The lower bound remains 1, and all retrieval, grouping, and compression settings remain fixed. Table~\ref{tab:frequency-budget-sensitivity} gives the complete values, and Figure~\ref{fig:frequency-budget-sensitivity} shows the coverage--growth trade-off.

\begin{table}[H]
\centering
\small
\begin{tabular*}{\CompactTableWidth}{@{\extracolsep{\fill}}lrrrr@{}}
\toprule
Budget & Recall & $\Delta$ & 95\% paired CI & P95 Size \\
\midrule
$B=1$ & 96.73 & $-0.50$ & [$-0.85$, $-0.18$] & 86 \\
$B=2$ & 96.90 & $-0.33$ & [$-0.60$, $-0.10$] & 89 \\
\textbf{$B=3$ (unified)} & \textbf{97.23} & 0.00 & [0.00, 0.00] & \textbf{103} \\
$B=4$ & 97.13 & $-0.10$ & [$-0.30$, 0.10] & 110 \\
$B=6$ & 97.08 & $-0.15$ & [$-0.45$, 0.15] & 130 \\
$B=12$ & 96.55 & $-0.68$ & [$-1.13$, $-0.25$] & 207 \\
Off & 81.15 & $-16.08$ & [$-17.48$, $-14.65$] & 1,044 \\
\bottomrule
\end{tabular*}
\caption{Frequency-budget sensitivity on 2WikiMultihopQA. Recall and $\Delta$ are percentages and percentage points, respectively. Paired CIs compare each setting with $B=3$. P95 is the 95th percentile of the per-question maximum candidate-group size before final compression. Bold marks the default setting.}
\label{tab:frequency-budget-sensitivity}
\end{table}

Recall is maximized at an intermediate connection budget rather than increasing with group size. At $B=1$ and $B=2$, the budget rejects some valid bindings through shared entities. Increasing it to $B=3$ raises Recall to 97.23. Further relaxation admits more connections through frequent entities: P95 increases from 103 at $B=3$ to 207 at $B=12$, while Recall decreases to 96.55. Disabling the budget increases P95 to 1,044 and reduces Recall to 81.15. The paired intervals place $B=4$ and $B=6$ on the same local plateau as the default, whereas $B=1$, $B=2$, $B=12$, and Off are lower. These results establish the intended selectivity trade-off: an overly restrictive budget breaks valid chains, whereas an overly permissive budget merges competing relation instances and causes useful evidence to be lost during later compression.

\section{Case Study: Cross-Layer Relation Connection}
\label{app:musique-case-study}

Table~\ref{tab:musique-case-study} uses a three-hop MuSiQue question to compare how ROPE, IRCoT, and G-Reasoner retrieve and organize the same cross-document evidence chain.

\begingroup
\small
\setlength{\tabcolsep}{5pt}
\renewcommand{\arraystretch}{1.16}
\begin{longtable}{@{}>{\raggedright\arraybackslash}p{0.14\textwidth}
  >{\raggedright\arraybackslash}p{\dimexpr\WideTableWidth-0.14\textwidth-2\tabcolsep\relax}@{}}
\toprule
\endhead
\multicolumn{2}{@{}l@{}}{\footnotesize Table~\ref{tab:musique-case-study} continues on the next page.}\\
\endfoot
\bottomrule
\caption{Cross-method execution traces for a three-hop MuSiQue example.}
\label{tab:musique-case-study}\\
\endlastfoot
Question & What treaty ceded territory to the US extending west to the body of water by the city where Write This Down was formed? \\
\midrule
Ground Truth & Treaty of Paris \\
\midrule
Supporting Chain
& Write This Down $\xrightarrow{\text{formed in}}$ Minneapolis, Minneapolis $\xrightarrow{\text{located by}}$ Mississippi River, and Treaty of Paris $\xrightarrow{\text{ceded territory west to}}$ Mississippi River. \\
\midrule
\textbf{ROPE}
& \textbf{1. Retrieve three evidence layers in parallel.} The three relation layers retrieve ``Write This Down ... from Minneapolis,'' ``The city ... [includes] the Mississippi River,'' and ``Treaty of Paris ... ceded the lands ... to the Mississippi River'' at ranks 1, 43, and 1.\\
& \textbf{2. Build a chain through shared entities.} The first two sentences intersect on \{Minneapolis\}, and the latter two intersect on \{Mississippi River\}. Grouping therefore connects the three relation instances into Write This Down $\leftrightarrow$ Minneapolis $\leftrightarrow$ Mississippi River $\leftrightarrow$ Treaty of Paris.\\
& \textbf{3. Form the answer group.} The first group contains 11 sentences and covers all $3/3$ supporting titles. All three decisive sentences occur in one evidence group, allowing the answer model to recover Treaty of Paris.

\textbf{Prediction:} Treaty of Paris (1783) (correct). \\
\midrule
IRCoT
& \textbf{1. Form an incorrect first-round hypothesis.} The original question retrieves \texttt{Write This Down (band)}, \texttt{Military history of the United States}, and \texttt{Mexican Cession}. Intermediate reasoning correctly identifies Minneapolis, but the territory-cession passages shift the candidate answer toward Treaty of Guadalupe Hidalgo.

\textbf{2. Reinforce the drift in later retrieval.} Rounds 2--3 query with the intermediate reasoning and repeatedly return \texttt{Treaty of Guadalupe Hidalgo} and \texttt{Mexican Cession}. Round 3 mentions Treaty of Paris but misreads its territorial boundary with the Mississippi River and turns toward Native American land treaties.

\textbf{3. Miss the bridge evidence.} At the step limit, reranked results remain dominated by incorrect branches such as Mexican Cession. \texttt{Write This Down (band)} falls to rank 6, and the Minneapolis bridge document is absent, so the Minneapolis $\rightarrow$ Mississippi River connection cannot be established.

\textbf{Prediction:} The answer cannot be determined from the provided passages (incorrect). \\
\midrule
G-Reasoner
& \textbf{1. Construct query-specific start nodes.} Entity seeds favor broad western-territory concepts such as \texttt{washington territory} and \texttt{lost western territories}. Document seeds include the first- and final-hop documents but also activate two Mexican Cession branches.

\textbf{2. Propagate and rank documents with the learned graph model.} The top-5 after six QueryNBFNet layers covers Write This Down $\rightarrow$ Minneapolis, but most positions contain documents about Mexican Cession and the southwestern United States, biasing later relations toward the wrong branch.

\textbf{3. Truncate the decisive final hop.} The target document \texttt{Military history of the United States\_4}, which explicitly links Treaty of Paris to the Mississippi River, is ranked seventh and does not enter the QA context. Higher-ranked Mexican Cession passages lead the answer model down the wrong treaty branch.

\textbf{Prediction:} Treaty of Guadalupe Hidalgo (incorrect). \\
\end{longtable}
\endgroup

The case illustrates how the aggregate gains arise from one evidence chain. Although the middle relation sentence is ranked 43rd within its layer, it is retained because it does not compete directly with the more easily matched first and final hops. Shared-entity binding then connects the three independently retrieved relation instances into one evidence group. IRCoT commits to an incorrect treaty hypothesis and carries that error into later retrieval, whereas G-Reasoner's global ranking allows the Mexican Cession branch to occupy the top-5 context. ROPE instead preserves candidates for each required relation until their entities can be bound, and ranks the resulting connected groups afterward. The example demonstrates why item-level relevance alone is insufficient for multi-hop retrieval: the selected items must also form the relation chain specified by the question.

\section{Online Retrieval Scalability under Controlled Corpus Expansion}
\label{app:corpus-expansion}

This section examines ROPE's online retrieval scalability: as the corpus and the number of potentially matching relation instances grow, can the system preserve high supporting-evidence recall within a controlled increase in candidate scope, keep online retrieval and assembly costs growing smoothly, and maintain a stable final evidence size?

We evaluate retrieval under three nested 2WikiMultihopQA corpora containing 21,501, 50,002, and 100,003 sentences. The expanded corpora append distractor passages from the 2Wiki development set. We normalize titles, exclude every passage whose title occurs in the frozen corpus, retain one context per remaining title, and order the resulting distractors deterministically. Each larger corpus is therefore a strict prefix extension of the preceding one. The same 1,000 questions, supporting-title annotations, retrieval mechanisms, and top-three delivered evidence groups are used at every scale. Corpus preprocessing, contextual alias linking, and sentence indexes are rebuilt independently and completely for each corpus.

A placeholder-relation query describes the relation to retrieve but does not yet contain the corresponding intermediate entity, so it can discover candidates only from relation semantics. As the corpus grows, the number of relation instances matching the same query also increases. We therefore increase $N_{\mathrm{large}}$ so that the correct instances can reach subsequent entity binding and evidence assembly. To control candidate-reading and assembly costs, however, candidate depth grows more slowly than corpus size. For the three corpora, $N_{\mathrm{large}}$ is set to 7,500, 15,000, and 25,000. As the corpus grows $4.65\times$, from 21,501 to 100,003 sentences, candidate depth grows $3.33\times$. Thus, $N_{\mathrm{large}}/|\mathcal S|$ decreases from 34.9\% to 30.0\% and 25.0\%. This setting broadens absolute relation-recall coverage while progressively tightening the relative candidate budget. ROPE then uses relation dependencies, entity-consistent connections, and large-group compression to reduce the expanded internal candidate space to compact final evidence.

Table~\ref{tab:corpus-expansion} reports supporting-title Recall, local online retrieval time, and final output size. Local online time uses the same frozen question decompositions and includes query encoding, vector search, payload retrieval, and deterministic evidence-group construction. Offline index construction and QA are excluded. P95 output is the 95th percentile of the largest delivered evidence group for each question.

\begin{table}[H]
\centering
\small
\begin{tabular*}{\CompactTableWidth}{@{\extracolsep{\fill}}rrrrrrr@{}}
\toprule
Sentences & Scale & $N_{\mathrm{large}}$ & $N_{\mathrm{large}}/|\mathcal S|$ & Recall & Time (s/q) & P95 Output \\
\midrule
21,501  & $1.00\times$ & 7,500  & 34.9\% & 97.23 & 0.0972 & 47.0 \\
50,002  & $2.33\times$ & 15,000 & 30.0\% & 96.18 & 0.1470 & 49.0 \\
100,003 & $4.65\times$ & 25,000 & 25.0\% & 94.58 & 0.2234 & 48.1 \\
\bottomrule
\end{tabular*}
\caption{Online retrieval under controlled corpus expansion on 2WikiMultihopQA. $N_{\mathrm{large}}$ is the placeholder-relation candidate-layer depth before entity assembly. Time is average local online retrieval time per question, and P95 Output is the sentence count of the largest delivered evidence group.}
\label{tab:corpus-expansion}
\end{table}

\paragraph{Retrieval quality.}
As the corpus grows $4.65\times$ and relative candidate depth falls from 34.9\% to 25.0\%, supporting-title Recall decreases by only 2.65 points, from 97.23 to 94.58. The 95\% bootstrap CI at 100,003 sentences is 93.65--95.43. All appended passages are title-disjoint distractors, so this result directly tests the stability of relation recall against a growing number of competing relation instances. The absolute candidate depth grows moderately with the corpus to preserve discovery scope for unresolved placeholder relations. Separate relation layers prevent candidates for different question steps from suppressing one another, and subsequent dependency constraints and entity binding remove candidates incompatible with the question chain. This continuous process allows ROPE to retain most supporting evidence in the larger relation-instance space.

\paragraph{Online cost.}
When corpus size grows $4.65\times$, average local online retrieval time increases from 0.0972 to 0.2234 seconds per question, or $2.30\times$, and remains below 0.23 seconds at the largest scale. On the query side, the question decompositions and number of relation queries remain unchanged across scales, while the placeholder-relation candidate depth grows by a controlled $3.33\times$. Relation layers continue to be retrieved in parallel and subsequent assembly remains deterministic. Although the full vector index expands with the corpus, candidate reading and assembly are bounded by the controlled candidate depth. This limits post-retrieval processing cost and is consistent with the observed total online-time growth remaining below the corpus expansion factor. At the largest scale, the exact index occupies 0.552~GiB and peak memory on either GPU is 1.50~GiB.

\paragraph{Output size.}
Although the corpus and internal candidate layer expand together, the P95 size of the largest delivered evidence group remains nearly unchanged at 47.0, 49.0, and 48.1 sentences across the three scales. This result directly reflects the convergence imposed by controlled assembly: only entity-consistent candidates may connect along specified dependency layers, selectivity limits prevent frequent entities from drawing unrelated instances into a group, and groups exceeding the cap are compressed by relation layer. The broader internal discovery scope therefore does not propagate into longer final evidence.

Overall, under $4.65\times$ controlled corpus expansion, ROPE retains a supporting-title Recall of 94.58, online processing time grows by only $2.30\times$, and the P95 final evidence-group size remains nearly unchanged. These results validate ROPE's online retrieval scalability: relation recall expands with the corpus to protect supporting-evidence coverage, controlled candidate depth limits the growth of online processing cost, and selective assembly decouples final evidence size from corpus size. ROPE can therefore broaden evidence discovery over a larger corpus without requiring online cost or answer context to grow in direct proportion to corpus size.

\section{Per-Dataset Efficiency Details}
\label{app:quality-cost-details}

The main paper reports equal-weight averages across the three datasets to summarize the overall quality--cost relationship. This section gives wall-clock time and total token use for each dataset.

\paragraph{Runtime Environment.}
All local preprocessing and retrieval experiments run on one server with two Intel Xeon E5-2660 v4 CPUs (28 physical cores and 56 hardware threads in total), 128 GB RAM, and two NVIDIA GeForce RTX 2080 Ti GPUs with 11 GB memory each. The server runs Ubuntu 22.04.5 LTS (x86\_64, Linux 5.15.0-126-generic), NVIDIA driver 535.183.01, and Python 3.9.25. For GFM-RAG and G-Reasoner, we use the authors' official checkpoints for their graph retrieval models, without retraining or fine-tuning. Exact versions of Python packages and model components are pinned in \texttt{requirements.txt} at the root of the submitted code. All local runtimes in the main paper and this appendix were measured in this environment.

\paragraph{Method Configuration.}
All methods use the default configurations from their official repositories. For fair comparison, we standardize the text retrieval encoder and answer model to Qwen3-Embedding-0.6B and GPT-4o-mini, respectively. All other method-specific settings remain at their official defaults.

\paragraph{Wall-Clock Accounting.}
Wall-clock time records a complete cold-start run under the configurations reported above, including offline corpus-index construction, retrieval, answer generation, and evaluation. Each run starts from empty caches: neither index caches nor per-question results from retrieval, intermediate reasoning, answer generation, or semantic evaluation are reused. For ROPE, we report \texttt{total\_wall\_time\_sec} from the unified workflow timing file.

\paragraph{Token Accounting.}
Total tokens are the input and output tokens of every LLM call required by a complete dataset run:
\begingroup\small
\[
T_{\mathrm{total}}=\sum_{c\in\mathcal{C}}
\left(T^{(c)}_{\mathrm{prompt}}+T^{(c)}_{\mathrm{completion}}\right),
\]
\endgroup
where $\mathcal{C}$ contains the calls executed by a method for offline dataset processing, query processing, answer generation, and LLM-based semantic evaluation. Tokens are counted from their actual inputs and outputs. Base-model training, weight downloads, local embedding, graph computation, and deterministic retrieval use no API tokens. Table~\ref{tab:token-accounting-scope} lists the LLM stages counted for each method.

\begin{table}[H]
\centering
\small
\begin{tabularx}{\WideTableWidth}{@{}l>{\raggedright\arraybackslash}X@{}}
\toprule
Method & LLM Stages Included in Total Tokens \\
\midrule
E$^2$GraphRAG & LLM calls for graph construction and hierarchical processing, answer generation, and LLM semantic evaluation. \\
HippoRAG & Passage OpenIE, query entity extraction, answer generation, and LLM semantic evaluation. \\
GFM-RAG & Passage OpenIE, query entity extraction, answer generation, and LLM semantic evaluation. Training of the released GFM model is not charged again per test dataset. \\
HippoRAG2 & Passage OpenIE, query-time LLM reranking, answer generation, and LLM semantic evaluation. \\
LinearRAG & Answer generation and LLM semantic evaluation. Tri-Graph construction and retrieval are local non-LLM computation. \\
G-Reasoner & Passage OpenIE, query entity extraction, enabled LLM filtering, answer generation, and LLM semantic evaluation. The fact filter is disabled here and therefore uses no tokens. \\
IRCoT & Per-question intermediate reasoning, final QA, and LLM semantic evaluation. Qwen3-Embedding-0.6B encoding, vector retrieval, and offline corpus embedding are local non-LLM computation. \\
\textbf{ROPE} & Question decomposition, answer generation, and LLM semantic evaluation. spaCy preprocessing, embedding retrieval, and controlled evidence-group construction are local non-LLM computation. \\
\bottomrule
\end{tabularx}
\caption{LLM stages included in each method's total token count. Prompt and completion tokens are counted for every listed stage.}
\label{tab:token-accounting-scope}
\end{table}

\paragraph{Average Retrieval-Time Scope.}
Average retrieval time is the mean per-question latency of each method's online retrieval path, including any intermediate reasoning required to issue later queries. For all methods, it excludes offline corpus processing and graph construction, model loading, final answer generation, and LLM semantic evaluation. For ROPE, we report the unified workflow field \path{retrieval_latency_summary.mean_latency_sec}. Table~\ref{tab:retrieval-time-scope} lists the timed stages.

\begin{table}[H]
\centering
\small
\begin{tabularx}{\WideTableWidth}{@{}l>{\raggedright\arraybackslash}X@{}}
\toprule
Method & Query-Side Stages Included in Average Retrieval Time \\
\midrule
E$^2$GraphRAG & Query retrieval over the built index, candidate ranking, and evidence return. \\
HippoRAG & Query entity processing, entity linking, graph propagation, and passage ranking. \\
GFM-RAG & GFM retriever forward pass, entity/document scoring, and top-$k$ document retrieval in Stage 3. \\
HippoRAG2 & Query entity processing, graph retrieval and propagation, LLM reranking, and top-$k$ passage return. \\
LinearRAG & Query seed construction, propagation over the Tri-Graph, passage ranking, and top-$k$ return. \\
G-Reasoner & Retrieval-model forward pass, candidate scoring, and top-$k$ evidence output in Stage 2 prediction. \\
IRCoT & Serial online service time for iterative retrieval, query encoding, and intermediate reasoning. \\
\textbf{ROPE} & Question decomposition, subquery encoding, candidate-sentence retrieval, and controlled evidence-group construction and ranking. \\
\bottomrule
\end{tabularx}
\caption{Query-side stages included in each method's average retrieval time.}
\label{tab:retrieval-time-scope}
\end{table}

\Needspace{14\baselineskip}
Table~\ref{tab:retrieval-latency-by-dataset} reports average online query-side latency by dataset.

\begin{table}[H]
\centering
\small
\begin{tabular*}{\CompactTableWidth}{@{\extracolsep{\fill}}lrrr@{}}
\toprule
Method & HotpotQA & 2WikiMultihopQA & MuSiQue \\
\midrule
E$^2$GraphRAG & \underline{0.3123} & \underline{0.3051} & \underline{0.3149} \\
HippoRAG & 2.1675 & 1.1865 & 2.5487 \\
GFM-RAG & 0.3918 & 0.4526 & 0.4875 \\
HippoRAG2 & 5.6217 & 1.9732 & 4.0188 \\
LinearRAG & 0.5096 & 0.5613 & 0.4801 \\
G-Reasoner & 1.8662 & 1.3489 & 2.3483 \\
IRCoT & 3.3596 & 4.4538 & 5.6057 \\
\textbf{ROPE} & \textbf{0.2810} & \textbf{0.2232} & \textbf{0.2827} \\
\bottomrule
\end{tabular*}
\caption{Average online query-side time by dataset (s/question). Bold and underline mark the best and second-best results.}
\label{tab:retrieval-latency-by-dataset}

\end{table}

ROPE has the lowest online retrieval latency on all three datasets, remaining within 0.2232--0.2827 seconds across short bridge questions, parallel branches, and longer chains. IRCoT increases from 3.3596 to 5.6057 seconds because questions with more hops require more serial retrieval and reasoning rounds. ROPE compiles the dependencies once, retrieves the corresponding relation layers in parallel, and performs deterministic assembly after retrieval. The latency result is therefore consistent with the retrieval design: question structure guides concurrent evidence discovery without requiring an intermediate answer at each hop.

\Needspace{16\baselineskip}
Table~\ref{tab:pipeline-accounting-by-dataset} summarizes wall-clock time and total tokens by dataset.

\begin{table}[H]
\centering
\small
\begin{tabular*}{\WideTableWidth}{@{\extracolsep{\fill}}lrrrrrr@{}}
\toprule
& \multicolumn{3}{c}{Wall-Clock Time (s)} & \multicolumn{3}{c}{Total Tokens (M)} \\
\cmidrule(lr){2-4}\cmidrule(lr){5-7}
Method & HotpotQA & 2Wiki & MuSiQue & HotpotQA & 2Wiki & MuSiQue \\
\midrule
E$^2$GraphRAG & 22,824 & 15,621 & 29,415 & 6.838 & 6.350 & 7.418 \\
HippoRAG & 8,077 & 4,954 & 9,094 & 13.101 & 8.715 & 15.156 \\
GFM-RAG & 6,594 & 4,476 & 7,337 & 13.231 & 8.629 & 15.106 \\
HippoRAG2 & 10,515 & 7,932 & 14,921 & 16.411 & 11.536 & 17.801 \\
LinearRAG & \textbf{2,581} & \textbf{1,827} & \textbf{2,700} & 5.728 & 5.518 & \underline{5.797} \\
G-Reasoner & 16,008 & 8,498 & 14,622 & 13.810 & 8.581 & 15.038 \\
IRCoT & 4,225 & 5,014 & 6,716 & \textbf{4.092} & \underline{4.932} & 6.503 \\
\textbf{ROPE} & \underline{2,853} & \underline{2,120} & \underline{2,877} & \underline{4.318} & \textbf{3.787} & \textbf{4.326} \\
\bottomrule
\end{tabular*}
\caption{Wall-clock time and total tokens by dataset. The main paper reports their equal-weight averages. Lower is better for both costs, with the best and second-best results in bold and underline.}
\label{tab:pipeline-accounting-by-dataset}
\end{table}

The complete pipeline exhibits the same quality--cost relationship. ROPE has the second-lowest wall-clock time on all three datasets and the lowest total token use on 2Wiki and MuSiQue. On HotpotQA, its token use is second to IRCoT. One-shot question decomposition avoids repeated intermediate reasoning calls, while sentence-level evidence groups omit passage context that is unrelated to the required relations. On 2Wiki and MuSiQue, ROPE uses 3.787M and 4.326M tokens, respectively, while retaining the strongest answer and complete-chain results reported in the main paper. Relation-driven organization therefore contributes to both quality and efficiency: it replaces hop-by-hop retrieval--intermediate-reasoning loops with parallel relation retrieval and allocates the answer context to connected supporting evidence.

\end{document}